\documentclass{article}

\usepackage{microtype}
\usepackage{graphicx}
\usepackage{subcaption}
\usepackage{booktabs} % for professional tables

\usepackage{hyperref}

\usepackage[preprint]{icml2027}

\usepackage{amsmath}
\usepackage{amssymb}
\usepackage{mathtools}
\usepackage{amsthm}

\usepackage{tcolorbox}
\tcbuselibrary{skins,breakable}
\definecolor{propbg}{RGB}{245,247,252}
\definecolor{propframe}{RGB}{208,218,234}
\definecolor{propaccent}{RGB}{40,85,150}
\tcolorboxenvironment{proposition}{
    enhanced,
    breakable,
    colback=propbg,
    colframe=propframe,
    boxrule=0.4pt,
    borderline west={2.2pt}{0pt}{propaccent},
    arc=2pt,
    outer arc=2pt,
    left=6pt,
    right=6pt,
    top=5pt,
    bottom=5pt,
    boxsep=0pt,
    before skip=6pt,
    after skip=6pt
}

\usepackage[capitalize,noabbrev]{cleveref}

\theoremstyle{plain}
\newtheorem{theorem}{Theorem}[section]
\newtheorem{proposition}[theorem]{Proposition}
\newtheorem{lemma}[theorem]{Lemma}

\theoremstyle{definition}

\theoremstyle{remark}
\newtheorem{remark}[theorem]{Remark}

\usepackage[textsize=tiny]{todonotes}

\icmltitlerunning{ChangeJEPA: Learning and Planning in the Space of Changes}

\begin{document}

\twocolumn[
  \icmltitle{ChangeJEPA: Learning and Planning in the Space of Changes
  }

  % the [accepted] option to the icml2027 package.


  \icmlsetsymbol{equal}{*}

  \begin{icmlauthorlist}
    \icmlauthor{Liang Yao}{yyy,kkk}
    \icmlauthor{Fan Liu}{yyy,kkk}
    \icmlauthor{Hongbo Lu}{sch,comp}
    \icmlauthor{Xiang Gu}{yyy}
    \icmlauthor{Yijun Shen}{ecnu}
    \icmlauthor{Chuanyi Zhang}{yyy}
    \icmlauthor{Pai Peng}{comp}
  \end{icmlauthorlist}

  \icmlaffiliation{yyy}{Hohai University}
  \icmlaffiliation{kkk}{Key Laboratory of Water Big Data Technology of the Ministry of Water Resources}
  \icmlaffiliation{sch}{Shanghai Jiao Tong University}
  \icmlaffiliation{ecnu}{East China Normal University}
  \icmlaffiliation{comp}{COWARobot}

  \icmlcorrespondingauthor{Fan Liu}{fanliu@hhu.edu.cn}
  \icmlcorrespondingauthor{Pai Peng}{pengpai\_sh@ 163.com}

  \icmlkeywords{Machine Learning, ICML}

  \vskip 0.3in
]



\printAffiliationsAndNotice{Liang Yao conducted this work during a research internship at COWARobot.\\}  % no special notice (required even if empty)

\begin{abstract}
A world model for planning should focus its predictive capacity on the changes that determine whether an agent reaches its goal. Joint-embedding predictive architectures (JEPAs) abstract away pixel-level detail, yet predicting future embeddings can still reward a model for reproducing static scene features that do little to distinguish the outcomes of different actions. We theoretically show that, for a class of geometric planning tasks, predicting task-relevant changes alone is sufficient to recover the same plan rankings and optimal decisions as predicting full future states. Building on this result, we introduce ChangeJEPA, a world model that learns and plans in the same space of geometric changes. During training, ChangeJEPA uses visual observations and action sequences to predict only cumulative changes in position, angle, and apparent scale measured directly from RGB trajectories. At planning time, ChangeJEPA measures the desired change between the current and goal images and ranks candidate action sequences by how closely their predicted effects match that change. With only two to six predicted scalars per horizon, ChangeJEPA achieves $97.81\%$ mean planning success across TwoRoom, PushT, Reacher, and Cube. Training on just $10\%$ of the data yields $95.69\%$ mean success. 
\href{https://github.com/1e12Leon/ChangeJEPA}{Code} is publicly available.

% With just two to six predicted scalars per horizon, ChangeJEPA achieves 90.61\% mean success across TwoRoom, PushT, Reacher, and Cube. Code will be publicly available at \url{https://github.com/1e12Leon/ChangeJEPA}.
\end{abstract}

\section{Introduction}

The ability to anticipate how actions change the world is fundamental to planning. World models~\citep{ha2018world,chua2018deep,lecun2022path,lu2026dawn} enable intelligent agents to evaluate the consequences of alternative actions internally, reducing the need for costly trial and error in the physical world. In visual goal-conditioned planning~\citep{assran2025v,terver2025drives}, an agent searches for an action sequence whose predicted outcome best matches a desired goal. This raises a question: \emph{What should a world model learn to predict for effective planning?}

Early visual world models predict future observations in pixel space~\citep{finn2017deep}, requiring them to capture fine-grained visual details that may have little relevance to planning. Joint-Embedding Predictive Architectures (JEPAs)~\citep{lecun2022path,assran2023self}, such as DINO-WM~\citep{zhou2024dino} and LeWorldModel~\citep{maes2026leworldmodel}, alleviate this problem by predicting future observations in learned representation spaces. However, these representations~\citep{toso2026learning,liu2026temporally,yao2026dronewam} can still retain substantial information shared across candidate futures. A world model can thus reduce its prediction loss by becoming increasingly accurate at predicting what stays the same, without improving its understanding of what different actions will change.

\begin{figure}[t]
    \centering
    \includegraphics[width=\columnwidth]{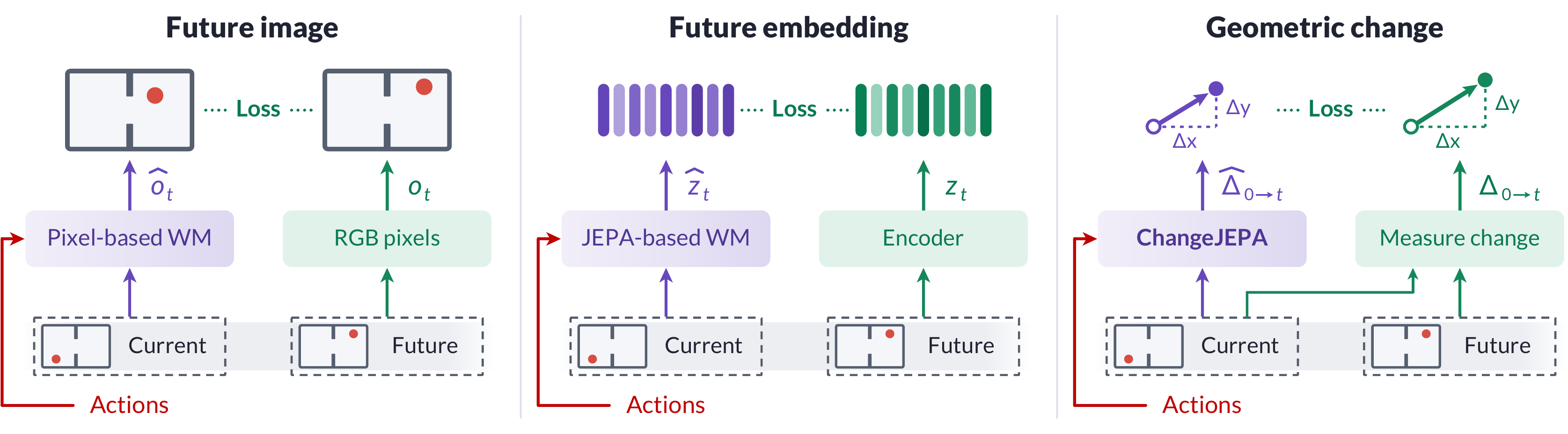}
    \caption{\textbf{What should a world model predict?}
    In TwoRoom, the walls constrain the agent's motion but remain
    fixed across candidate futures.
    A pixel-based world model predicts the future image, a JEPA
    predicts its embedding, and ChangeJEPA uses the room layout
    as context to predict only the agent's displacement.}
    \label{fig:change-planning}
\end{figure}

Consider an agent navigating between two rooms (Fig.~\ref{fig:change-planning}). The layout of the walls is essential for predicting the agent's motion~\citep{sobal2026learning}, yet the walls themselves remain unchanged regardless of the actions taken. Similarly, the geometry of an object~\citep{chi2025diffusion,zhou2024dino} determines how it responds to a push, while the resulting motion can be described by its translation and rotation. It highlights an important asymmetry between what a world model needs to observe and what it needs to predict. \emph{Can a world model learn and plan solely in the space of changes?}

We investigate this question by studying the \emph{decision sufficiency} of task-relevant changes. Our key observation is that all candidate futures share the same starting point. For instance, the distance between an agent's future position and its goal is exactly the distance between its resulting and desired displacements. We generalize this observation to a class of geometric planning tasks and prove that exact changes preserve the costs, rankings, and optimal decisions obtained from full future states. This suggests that the changes sufficient for evaluating plans can themselves serve as prediction targets for learning world models.

% Building on this insight, we introduce \textbf{ChangeJEPA}, a world model that learns and plans in the same space of geometric changes. During training, we extract cumulative changes in position, angle, and apparent scale directly from RGB trajectories at multiple temporal horizons. Conditioned on visual observations and action sequences, the predictor learns exclusively from these changes, allowing it to exploit rich visual context while focusing its predictions on task-relevant dynamics.

% At planning time, the same representation of changes serves to specify goals and evaluate candidate plans. Given the current and goal observations, we extract the \emph{desired change} and search for an action sequence whose \emph{predicted change} best matches it. We initialize the Cross-Entropy Method (CEM) with actions retrieved from training trajectories with similar initial configurations and observed changes. Following execution, the agent measures the remaining change required to reach the goal and refines its plan accordingly, enabling closed-loop planning entirely in the space of changes.
Building on this insight, we introduce \textbf{ChangeJEPA}, a world model that learns and plans in the same space of geometric changes. During training, the model predicts only cumulative changes in position, angle, and apparent scale measured directly from RGB trajectories at multiple horizons. At planning time, we extract the \emph{desired change} from the current and goal observations and use the Cross-Entropy Method (CEM) to search for actions whose \emph{predicted change} best matches it. We initialize the search with actions retrieved from similar training trajectories and refine the plan based on the remaining change after execution.

% Our preliminary experiments demonstrate the potential of ChangeJEPA to achieve competitive planning performance with compact predictions across diverse visual control tasks. We will present a more comprehensive experimental evaluation in the next version of this paper. Our contributions are summarized as follows: 
Across four tasks, ChangeJEPA achieves $97.81\%$ mean planning success. On PushT, we test whether changing the goal reverses the model's preference between two orders of the same pushes. With the predictor weights fixed, switching from feature matching to change matching raises paired accuracy from $61.97\%$ to $90.24\%$. 

Our contributions are summarized as follows: 

% \paragraph{Contributions.}
\begin{itemize}
    \item We provide a theoretical foundation for understanding when task-relevant changes are sufficient for optimal planning.
    \item We introduce \textbf{ChangeJEPA}, a unified framework for learning and planning in the space of changes, enabling world models to focus their predictive capacity on task-relevant dynamics.
    \item We show that compact change predictions support data-efficient planning and that the choice of scoring space can substantially affect action selection.
\end{itemize}

\section{Related Work}

\subsection{World Models}

World models allow agents to learn policies from imagined experience~\citep{ha2018world,hafner2019dream} or to evaluate candidate actions at decision time~\citep{hafner2019learning,hansen2022temporal}. In visual planning, \citet{finn2017deep} predict future images to estimate the probability that a designated pixel reaches its target. PointWorld~\citep{huang2026pointworld} predicts dense 3D motion and scores plans by how closely selected points approach their targets. Both planners score only a small part of the motion their models predict. ConfigWM~\citep{shen2026configwm} further explores task-relevant world modeling by conditioning perception on language descriptions to selectively retain visual information relevant to the current task.

\subsection{Joint-Embedding Predictive Architectures}

JEPAs predict target representations from context~\citep{lecun2022path}. I-JEPA~\citep{assran2023self} and V-JEPA~\citep{bardes2024v} apply this principle to masked image and video regions, respectively. VL-JEPA~\citep{chen2025vl} predicts text embeddings from visual inputs and text queries. For visual planning, DINO-WM~\citep{zhou2024dino} and V-JEPA~2-AC~\citep{assran2025v} predict future embeddings in pretrained feature spaces given an action sequence. LeWM~\citep{maes2026leworldmodel} learns the encoder and predictor jointly, while Fast-LeWM~\citep{gao2026fast} predicts future embeddings for multiple action prefixes in parallel.

\subsection{Learning from Change}

PETS~\citep{chua2018deep} and AD-WM~\citep{qiu2026ad} predict increments in physical and latent states, respectively. Delta-JEPA~\citep{zhang2026delta} infers actions from latent differences, while PSG-JEPA~\citep{yan2026forward} uses joint rotations as auxiliary targets. ResWAM~\citep{fan2026reswam} jointly predicts actions and visual residuals. Res-JEPA~\citep{resjepa} accumulates predicted latent residuals and compares the resulting embedding with the goal embedding. ChangeJEPA predicts geometric changes and scores plans by matching them directly to the change measured between the current and goal images.

% The choice of \emph{which changes to predict} has direct implications for planning. Subtracting the current embedding from both the predicted and goal embeddings preserves their Euclidean distance, including any contribution from task-irrelevant motion. ChangeJEPA trains its predictor solely on cumulative changes in task-relevant geometric quantities measured from RGB trajectories. At planning time, we use the same measurements to express the visual goal as a desired change and rank plans by how closely their predicted changes match it.

% ======================================================================
% BEGIN MAIN PAPER THEORY SECTION (paste into main text)
% ======================================================================
\section{Theoretical Analysis}
\label{sec:theory}

% Visual goal-conditioned planning does not require predicting full future pixel frames or generic latent states that encode task-irrelevant appearance details. ChangeJEPA exploits an asymmetry between \emph{rich input conditioning} and \emph{compact future supervision}: the predictor conditions on the available observation--action history $\mathcal{I}$ (which supplies dynamical context such as obstacle layout, contact configuration, and recent motion), while supervising only the cumulative geometric changes that enter future task scoring.

% Fix the current history $\mathcal{I}$ and an observed goal over a planning horizon $H$ with action space $\mathcal{A}^H$. Assume the scored task-geometry response and true trajectory cost are conditionally deterministic given $(\mathcal{I},u)$ (see Appendix~\ref{app:stochastic} for stochastic extensions), and let $\tau(u)=(s_0,\dots,s_H)$ denote a compatible physical realization under candidate action sequence $u\in\mathcal{A}^H$. Because dynamical context is conditioned through $\mathcal{I}$, the predicted task geometry $q_h=q(s_h)\in\mathcal{Q}$ itself need not form a Markov state. Given identifiable current and goal geometry $q_0,q_g\in\mathcal{Q}$ in a shared coordinate frame, define cumulative changes
% \[
%     \Delta_h = \chi_{q_0}(q_h), \qquad \Delta_g = \chi_{q_0}(q_g),
% \]
% and collect the changes at the finite nonempty set of scored times $\mathcal{T}\subseteq\{1,\dots,H\}$ into $Z_u=\Phi(\tau(u)):=(\Delta_h)_{h\in\mathcal{T}}$. Let $J(u)=C_g(\tau(u))\ge 0$ denote the true candidate cost.
Predicting how actions affect the world may require rich visual context, yet evaluating their consequences may depend on only a few geometric quantities. We investigate when changes in these quantities suffice to preserve planning decisions. Fix the observation--action history $\mathcal{I}$, an observed goal, and a planning horizon $H$. For each action sequence $u\in\mathcal{A}^H$, let $\tau(u)=(s_0,\dots,s_H)$ denote a compatible trajectory and $q_h=q(s_h)\in\mathcal{Q}$ its task geometry at step $h$. Since $\mathcal{I}$ supplies the dynamical context, $q_h$ need not form a Markov state. Assume the scored geometry and trajectory cost are deterministic given $(\mathcal{I},u)$ (see Appendix~\ref{app:stochastic} for stochastic extensions). Given identifiable current and goal geometry $q_0,q_g\in\mathcal{Q}$ in a shared coordinate frame, define cumulative changes
\[
    \Delta_h = \chi_{q_0}(q_h), \qquad \Delta_g = \chi_{q_0}(q_g).
\]
For a nonempty set of scored times $\mathcal{T}\subseteq\{1,\dots,H\}$, let $Z_u=\Phi(\tau(u)):=(\Delta_h)_{h\in\mathcal{T}}$ and $J(u)=C_g(\tau(u))\geq 0$ denote the change trajectory and true cost, respectively.

\begin{proposition}[Task-geometry sufficiency and anchor cancellation]
\label{prop:main}
% \emph{(i) Eliminating irrelevant future appearance.}
% Suppose the task cost depends on future states only through task geometry, $C_g(\tau)=\ell((q_h)_{h\in\mathcal{T}},q_g)$, and $\chi_{q_0}$ admits a measurable reconstruction map $R_{q_0}(\chi_{q_0}(q))=q$ on the reachable domain. Then the induced cost
% \[
%     F(z,d) := \ell\bigl((R_{q_0}(z_h))_{h\in\mathcal{T}},\, R_{q_0}(d)\bigr)
% \]
% satisfies $F(Z_u,\Delta_g)=J(u)$ for every $u\in\mathcal{A}^H$, preserving all candidate costs, rankings, and optimal decisions while omitting all future visual variables absent from $\ell$.

\emph{(i) Sufficiency of task geometry.} Suppose $C_g(\tau)=\ell((q_h)_{h\in\mathcal{T}},q_g)$ for a measurable $\ell$, and let $R_{q_0}$ be a measurable map satisfying $R_{q_0}(\chi_{q_0}(q))=q$ for all reachable and goal geometries. For fixed $q_0$, define
\[
F(z,d):=\ell\big((R_{q_0}(z_h))_{h\in\mathcal{T}},R_{q_0}(d)\big).
\]
Then $F(Z_u,\Delta_g)=J(u)$ for every $u\in\mathcal{A}^H$, preserving all candidate costs, rankings, and optimal decisions.

\emph{(ii) Anchor-independent scoring.} Suppose $J(u)=\operatorname{Agg}((d(q_h,q_g))_{h\in\mathcal{T}})$ for a fixed temporal aggregation function $\operatorname{Agg}$ and a task metric $d$. Assume there exists a common metric $d_\Delta$ such that
\[
d(q,q')=d_\Delta\bigl(\chi_{q_0}(q),\chi_{q_0}(q')\bigr)
\]
for every admissible anchor $q_0$ and all relevant geometries $q,q'$. Then
\[
F_\Delta(Z_u,\Delta_g):=\operatorname{Agg}\bigl((d_\Delta(\Delta_h,\Delta_g))_{h\in\mathcal{T}}\bigr)=J(u).
\]
Thus, candidate plans can be evaluated directly in change space without reconstructing absolute future states.
\end{proposition}

% In practice, planning evaluates learned point predictions $\widehat{Z}_u$, an extracted relative goal $\widehat{\Delta}_g$, and---in settings such as monocular 3D manipulation---an observable change proxy $\widetilde{F}$ in place of $C_g$. The next proposition bounds the resulting single-horizon planning suboptimality.
In practice, a planner evaluates predicted change trajectories $\widehat{Z}_u$ against an estimated goal change $\widehat{\Delta}_g$. For tasks involving partially observable geometry, such as monocular 3D manipulation, the planner may also rely on an observable proxy $\widetilde{F}$ for the task cost $C_g$. The following proposition characterizes how these approximations and finite candidate coverage affect action selection within a planning query.

\begin{proposition}[Planning stability under approximate prediction and search]
\label{prop:stability}
Fix a feasible reference action set $\mathcal{V}\subseteq\mathcal{A}^H$ prior to scoring, and let $\Omega_{\mathcal{V}}=\{\tau(u):u\in\mathcal{V}\}$. Equip the change-trajectory and goal-change spaces with metrics $d_Z,d_G$, and suppose the planning score $\widetilde{F}$ satisfies, on a bounded domain containing the true and predicted arguments over $\mathcal{V}$,
\[
    |\widetilde{F}(z,d)-\widetilde{F}(z',d')| \le L_\Delta d_Z(z,z') + L_g d_G(d,d').
\]
Let $\varepsilon_{\mathcal{V}}=\sup_{u\in\mathcal{V}} d_Z(\widehat{Z}_u,Z_u)$ and $d_G(\widehat{\Delta}_g,\Delta_g)\le\varepsilon_g$, and define the local proxy residual and total score error
\[
\begin{aligned}
    \rho_{\mathcal{V}} &:= \sup_{\tau\in\Omega_{\mathcal{V}}} \bigl|C_g(\tau)-\widetilde{F}(\Phi(\tau),\Delta_g)\bigr|, \\
    \eta_{\mathcal{V}} &:= \rho_{\mathcal{V}} + L_\Delta\varepsilon_{\mathcal{V}} + L_g\varepsilon_g,
\end{aligned}
\]
with $\rho_{\mathcal{V}}=0$ whenever $\widetilde{F}$ is an exact change score from Proposition~\ref{prop:main} measured in the same cost scale as $C_g$. Set $\widehat{J}(u)=\widetilde{F}(\widehat{Z}_u,\widehat{\Delta}_g)$. For any finite evaluated candidate pool $\mathcal{E}\subseteq\mathcal{V}$, selecting $\widehat{u}\in\arg\min_{u\in\mathcal{E}}\widehat{J}(u)$ satisfies
\[
    J(\widehat{u}) - \inf_{u\in\mathcal{V}} J(u)
    \le 2\eta_{\mathcal{V}} + \gamma_{\mathcal{E}},
\]
where $\gamma_{\mathcal{E}}:=\min_{u\in\mathcal{E}}J(u)-\inf_{u\in\mathcal{V}}J(u)$ is the sampling coverage gap on $\mathcal{V}$. Relative to the full action space $\mathcal{A}^H$, this yields
\[
\begin{aligned}
    J(\widehat{u}) - \inf_{u\in\mathcal{A}^H} J(u)
    &\le 2\eta_{\mathcal{V}} + \gamma_{\mathcal{E}} \\
    &\quad + \Bigl(\inf_{u\in\mathcal{V}} J(u) - \inf_{u\in\mathcal{A}^H} J(u)\Bigr).
\end{aligned}
\]
Furthermore, any pair $a,b\in\mathcal{V}$ with $J(b)-J(a) > 2\eta_{\mathcal{V}}$ retains its strict ranking $\widehat{J}(a)<\widehat{J}(b)$.
\end{proposition}

% \textbf{Implications and trade-offs.}
% Propositions~\ref{prop:main} and~\ref{prop:stability} clarify the role of each component in ChangeJEPA:
% (i)~\emph{Information sufficiency}: omitting task-irrelevant future appearance incurs zero decision loss in theory; whether avoiding nuisance prediction dimensions improves finite-sample accuracy $\varepsilon_{\mathcal{V}}$ is evaluated empirically;
% (ii)~\emph{Origin cancellation}: under translational, circular, and planar rigid-body metrics, relative change scoring removes dependence on the absolute world origin (given consistent coordinate scaling); and
% (iii)~\emph{Domain-restriction trade-off}: planning over the full action space ($\mathcal{V}=\mathcal{A}^H$) incurs zero restriction gap, whereas in tasks vulnerable to out-of-distribution model exploitation or 3D projection ambiguity (e.g., monocular 3D manipulation), restricting $\mathcal{V}$ to a data-supported neighborhood trades a bounded restriction gap $\inf_{\mathcal{V}}J-\inf_{\mathcal{A}^H}J$ for tighter worst-case prediction and proxy residuals $(\varepsilon_{\mathcal{V}},\rho_{\mathcal{V}})$. Proofs and geometric instantiations appear in Appendices~\ref{app:proofs}--\ref{app:stochastic}.
\textbf{Implications for ChangeJEPA.} Proposition~3.1 establishes when geometric changes suffice to preserve plan rankings and eliminate dependence on the global coordinate origin. Proposition~3.2 further highlights the role of goal estimation error $\varepsilon_g$. Since subtracting predicted motion can accumulate errors across planning queries, we recompute the remaining change directly from the current and goal observations after execution. Proofs and geometric instantiations appear in Appendices~\ref{app:proofs}--\ref{app:stochastic}.
% ======================================================================
% END MAIN PAPER THEORY SECTION
% ======================================================================

\begin{figure*}[t]
    \centering
    \includegraphics[width=\textwidth]{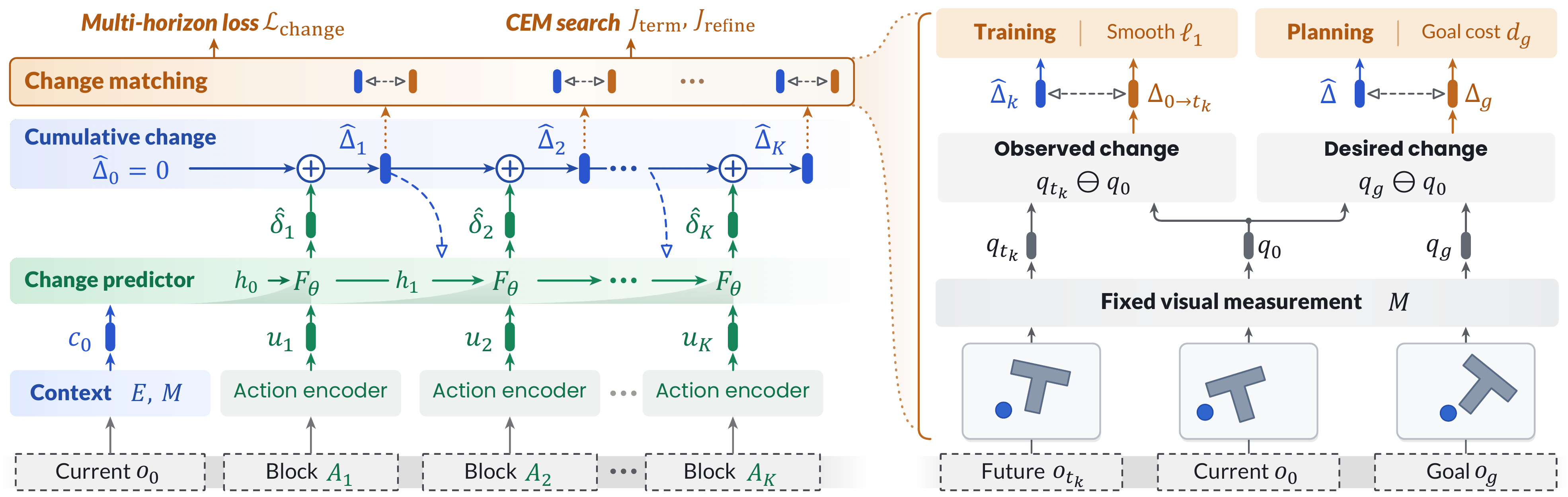}
    \caption{\textbf{Learning and planning with ChangeJEPA.}
    The predictor accumulates changes across action blocks (left).
    The target branch measures changes relative to the current
    image (right).
    During training, we match each prediction $\widehat{\Delta}_k$
    to the observed change $\Delta_{0\to t_k}$.
    During planning, CEM searches for actions whose predicted
    effect matches the change $\Delta_g$ specified by the goal image.}
    \label{fig:changejepa-method}
\end{figure*}

% Section 3 of ChangeJEPA. Requires amsmath.
\section{Methodology}
\label{sec:changejepa}

% \emph{ChangeJEPA} separates the visual context needed to predict motion from the physical quantities a planner needs to evaluate. A stationary wall, for example, constrains an agent's displacement. A context encoder captures the scene, including such constraints. A fixed target branch measures how observable physical quantities change between two images. An action-conditioned predictor maps the context and an action sequence into this change space.

% The same change representation connects learning, planning, and execution. During training, we predict the changes observed along recorded trajectories. During planning, we search for actions whose predicted effects match the desired change between the current and goal observations. After execution, we measure the remaining change from the updated observation and use it to guide subsequent planning.

\textbf{Notation.} A trajectory consists of RGB observations $o_0,\ldots,o_T$ and actions $a_0,\ldots,a_{T-1}$, where $a_t$ is applied after observing $o_t$. We group the actions into $K$ blocks of length $b$ and write $t_k=kb$, with $T=Kb$. The $k$-th block $A_k$ contains the actions from $t_{k-1}$ through $t_k-1$. We denote a candidate plan by $A=(A_1,\ldots,A_K)$ and the goal image by $o_g$.

\subsection{Learning to Predict Change}
\label{sec:changejepa-model}

\textbf{Change representation.} A fixed visual measurement function $(q_t,v_t)=M(o_t)$ returns geometric quantities $q_t$, such as image positions and joint angles, and a mask $v_t$ indicating which coordinates are visible. For two observations in a common coordinate frame, we define
\begin{equation}
    \Delta_{s\to t} = q_t \ominus q_s .
    \label{eq:cj-change}
\end{equation}
The operator $\ominus$ takes signed differences and wraps angular differences to $[-\pi,\pi)$. We use $\oplus$ for addition with the same angular convention. On coordinates visible at all three times, changes compose according to
\begin{equation}
    \Delta_{0\to t} = \Delta_{0\to s} \oplus \Delta_{s\to t}.
    \label{eq:cj-composition}
\end{equation}
% This identity lets us predict motion one block at a time and evaluate the cumulative change after any action prefix. An object may already be moving when an action begins, so the observed change can also reflect earlier actions.
This compositional property underlies the architecture in Figure~\ref{fig:changejepa-method}. It allows the predictor to estimate incremental changes over successive action blocks and accumulate them into predictions at multiple temporal horizons.

\textbf{Action-conditioned prediction.} A visual encoder $E$ provides scene context. We form $c_0=(E(o_0),q_0,v_0)$ once per rollout. The recurrent state $h_k$ carries the latest motion estimate and a learned memory. We initialize the motion from available observation history and set the memory to zero. Let $u_k$ contain the actions in $A_k$ and their encoding. With $\widehat{\Delta}_0=0$, a shared predictor rolls forward as
\begin{equation}
    \begin{aligned}
    (\widehat{\delta}_k,h_k) &= F_\theta(c_0,\widehat{\Delta}_{k-1},h_{k-1},u_k),\\
    \widehat{\Delta}_k &= \widehat{\Delta}_{k-1}\oplus\widehat{\delta}_k .
    \end{aligned}
    \label{eq:cj-rollout}
\end{equation}
% Here $\widehat{\delta}_k$ is the increment over block $k$, while $\widehat{\Delta}_k$ predicts the change from the initial observation to time $t_k$. The next block uses the estimated configuration $\widehat q_{t_k}=q_0\oplus\widehat{\Delta}_k$. During both training and planning, the model rolls forward using its own predictions.
Here $\widehat{\delta}_k$ predicts the incremental change $\Delta_{t_{k-1}\to t_k}$ over action block $A_k$, while $\widehat{\Delta}_k$ predicts the cumulative change $\Delta_{0\to t_k}$ relative to the initial observation. The next block uses the estimated configuration $\widehat{q}_{t_k}=q_0\oplus\widehat{\Delta}_k$. During both training and planning, the predictor rolls forward using its own predictions. We write $\widehat{\Delta}_k(A)$ when making the dependence on the candidate action sequence explicit.

\textbf{Multi-horizon supervision.} Two incorrect increments can cancel at the end of a rollout. We therefore supervise the cumulative change after every block. Let $\Omega$ contain the pairs $(k,j)$ for which coordinate $j$ is visible at both $0$ and $t_k$. We minimize a single objective
\begin{equation}
    \mathcal{L}_{\mathrm{change}} = \frac{1}{|\Omega|}\sum_{(k,j)\in\Omega} \rho\!\left( \frac{[\widehat{\Delta}_k\ominus\Delta_{0\to t_k}]_j} {\sigma_j} \right),
    \label{eq:cj-loss}
\end{equation}
where $\rho$ is the smooth $\ell_1$ loss and $\sigma_j$ is the standard deviation of one-block changes in coordinate $j$ over the training set. Future images enter only through $M$. Because $M$ is fixed, the predictor cannot reduce its loss by collapsing the targets. The objective contains no future embedding prediction term.

\subsection{Planning in Change Space}
\label{sec:changejepa-planning}

\textbf{Goal matching.} We obtain $(q_g,v_g)=M(o_g)$ and express the goal relative to the current observation. The desired change $\Delta_g$ and the cost of a predicted change $\widehat{\Delta}$ are
\begin{equation}
\begin{aligned}
    \Delta_g &= q_g \ominus q_0, \\
    d_g(\widehat{\Delta}) &= \left\|W_g(\widehat{\Delta}\ominus\Delta_g)\right\|_2^2.
\end{aligned}
\label{eq:cj-cost}
\end{equation}
The matrix $W_g$ rescales goal-relevant coordinates and uses $v_0$ and $v_g$ to exclude those missing from either image. The goal guides action selection. For a fixed observation history and action sequence, the model predicts the same motion for every goal.

Since both changes share the same origin, their difference satisfies
\begin{equation}
    \widehat{\Delta}_k\ominus\Delta_g = \widehat q_{t_k}\ominus q_g .
    \label{eq:cj-endpoint}
\end{equation}
For a fixed start, change matching and endpoint matching therefore rank plans identically under the same metric on the measured coordinates. The choice of $M$ determines which aspects of the scene require prediction. The encoder $E$ can still use the full scene to anticipate motion.

% \textbf{Initial search.} We use the cross-entropy method (CEM) to minimize the terminal cost $J_{\mathrm{term}}(A)=d_g(\widehat{\Delta}_K(A))$. To initialize the search, we retrieve a training segment with a similar starting configuration and observed change. Let $\phi(q,\Delta)$ concatenate standardized descriptors of the configuration and change. Given training segments with initial measurements $q_0^{(i)}$ and observed changes $\Delta^{(i)}$, we select
% \begin{equation}
%     i^\star = \arg\min_i \left\|\phi(q_0,\Delta_g) -\phi(q_0^{(i)},\Delta^{(i)})\right\|_2^2 .
%     \label{eq:cj-retrieval}
% \end{equation}
% The retrieved actions initialize the sampling mean. CEM repeatedly samples plans, scores their predicted outcomes, and refits the sampling distribution to the lowest-cost plans. We execute the mean action sequence of the final elite set.
\textbf{Initial search.} We use the cross-entropy method (CEM) to minimize the terminal change cost $J_{\mathrm{term}}(A)=d_g(\widehat{\Delta}_K(A))$. CEM iteratively samples action sequences and refits the sampling distribution to the lowest-cost candidates. We execute the mean action sequence of the final elite set. Details are provided in Appendix~\ref{app:cj-search}.

\textbf{Feedback from observed changes.} The realized effect of an action sequence may differ from its prediction. To account for this discrepancy, we remeasure the remaining change from the latest observation and the fixed goal image. Let $\tau_r$ denote the time of planning query $r$, with $\tau_0=0$ and $\Delta_g^{(0)}=\Delta_g$. For $r\geq1$, on coordinates visible at $\tau_{r-1}$, $\tau_r$, and in the goal image, Eq.~(2) gives
\begin{equation}
    \Delta_g^{(r)} = q_g\ominus q_{\tau_r}
    = \Delta_g^{(r-1)}\ominus\Delta_{\tau_{r-1}\to\tau_r}.
    \label{eq:cj-feedback}
\end{equation}
This update incorporates the observed effect of executed actions, preventing past prediction errors from accumulating in the remaining target. We reset the rollout origin to $o_{\tau_r}$ and update the goal cost $d_g^{(r)}$ using Eq.~\eqref{eq:cj-cost} with $\Delta_g^{(r)}$ and $W_g^{(r)}$, where $W_g^{(r)}$ uses the visibility masks $v_{\tau_r}$ and $v_g$.

% \text{Replanning.} If the goal remains unmet, we observe the scene again, reset the rollout origin, and recompute the remaining change. A terminal cost can miss a plan that reaches the goal early. Conversely, scoring only the closest instant can favor a plan that briefly passes through the goal. We therefore look for a window of $w$ consecutive steps during which the predicted outcome stays close to the goal.

% We interpolate the cumulative predictions linearly between block boundaries, following the shorter arc for angles. This gives a change $\widetilde{\Delta}_t(A)$ at each action step, with $\widetilde{\Delta}_{t_k}(A)=\widehat{\Delta}_k(A)$. We score each window by the largest error within it. The cost of a plan is the score of its best window
% \begin{equation}
%     J_{\mathrm{refine}}(A) = \min_{1\le s\le T-w+1}\; \max_{0\le j<w} d_g\!\left(\widetilde{\Delta}_{s+j}(A)\right).
%     \label{eq:cj-refine}
% \end{equation}
% For this second search, we restart CEM with zero mean in normalized action coordinates, omit retrieval, and execute the lowest-cost sequence sampled across all iterations.
\textbf{Replanning.} To favor plans that stay near the goal, we minimize the peak error in the best $w$-step window.

At query $r$, a candidate action sequence $A$ spans $K_r$ blocks over $H_r=K_r b$ steps. Let $\widehat{\Delta}_k^{(r)}(A)$ denote the predicted cumulative change after block $k$. We interpolate these predictions linearly between block boundaries, following the shorter arc for angles. The interpolated prediction $\widetilde{\Delta}_t^{(r)}(A)$ at local step $t$ satisfies $\widetilde{\Delta}_{kb}^{(r)}(A)=\widehat{\Delta}_k^{(r)}(A)$. We minimize
\begin{equation}
    J_{\mathrm{refine}}^{(r)}(A)
    = \min_{1\leq s\leq H_r-w+1}
    \max_{0\leq j<w}
    d_g^{(r)}\!\left(\widetilde{\Delta}_{s+j}^{(r)}(A)\right).
    \label{eq:cj-refine}
\end{equation}
We execute the first action block of the lowest-cost sequence sampled across all CEM iterations and repeat this procedure until goal is reached or execution budget is exhausted.

\section{Implementation of ChangeJEPA}
\label{sec:implementation}

We train ChangeJEPA separately on each of the four datasets released with LeWM~\citep{maes2026leworldmodel}. Across tasks, we use the same training objective and planner. The key design choice is which motions to measure from RGB observations.

\subsection{Constructing Change Targets from RGB}
\label{sec:change-targets}

For each task, we define a fixed measurement function $M$ using known object colors and geometry. We extract all targets from $224\times224$ RGB images without simulator states.

We sample 25-step windows every five steps. Pairing the initial frame $o_0$ with each block endpoint $o_{5k}$ gives five targets $\Delta_{0\to 5k}=q_{5k}\ominus q_0$ for $k=1,\ldots,5$. Each target measures the net motion over the first $k$ blocks. We supervise only coordinates visible in both frames. At planning time, the same operation on the current and goal images yields the desired change.

\textbf{TwoRoom.} We locate the red agent~\citep{sobal2026learning} using the contrast $r=R-\max\{G,B\}$. Its position $p_t$ is the $r$-weighted centroid of the agent mask. The target is its planar displacement $p_t-p_0$, which can be zero even for a nonzero action if a wall blocks the agent.

\textbf{PushT.} We segment the pusher and the T-shaped block~\citep{chi2025diffusion} by color. The pusher's centroid gives its position $p_t$. For the block, the silhouette centroid $c_t$ moves even when the block rotates about a fixed body origin. To separate translation from rotation, we estimate the principal axis of the block mask. We resolve its $180^\circ$ ambiguity by choosing the sign of the unit vector $n_t$ that makes the third central moment along this axis positive. This points $n_t$ toward the stem of the T. We recover the body origin and orientation as
\begin{equation}
p_t^B=c_t-\lambda n_t,\qquad \theta_t=\operatorname{atan2}(n_{t,y},n_{t,x}),
\label{eq:pusht-body}
\end{equation}
where $\lambda$ is the fixed offset between the body origin and the centroid. Applying Eq.~(1) to $q_t=(p_t,p_t^B,\theta_t)$ yields two planar displacements and a signed rotation. We use all five coordinates for both supervision and goal matching.

\textbf{Reacher.} We fit two connected links to the arm silhouette using the known shoulder location and projected link lengths~\citep{chua2018deep}. For absolute link directions $\alpha_t$ and $\beta_t$, we compute the shoulder and elbow angles as $q_t=(\alpha_t,\operatorname{wrap}(\beta_t-\alpha_t))$. The targets are the wrapped differences from the initial joint angles. When both links rotate together by the same angle, only the shoulder coordinate changes.

\textbf{Cube.} In the single-cube task from OGBench~\citep{park2025ogbench}, the gripper must move a cube to a goal position in 3D. A cube moving toward the camera can appear larger even if its projected center barely moves. We segment the cube and gripper separately and measure the centroid $p_t$ and visible area $S_t$ of each mask. Taking $\sqrt{S_t}$ as a measure of apparent linear size gives the change vector for each object
\begin{equation}
\Delta^{\mathrm{obj}}_{0\to t}=\left(p_t-p_0,\tfrac{1}{2}\log(S_t/S_0)\right).
\label{eq:cube-change}
\end{equation}
The scale term provides a cue to depth but is sensitive to partial occlusion. We supervise all six coordinates and score plans using only the three cube coordinates.

% 将原来的 Table 1 放在这里

\subsection{Training and Planning}
\label{sec:training-planning}

\textbf{Training.} We train LeWM for 10 epochs per task and freeze its visual encoder, image projector, and action encoder. We replace its dynamics predictor with a recurrent change predictor and train it together with two new projection heads for 40 epochs using only the change loss in Eq.~(4).

\textbf{Optimization.} We train on a single NVIDIA L20 GPU using AdamW with a batch size of 512 and weight decay of $5\times10^{-4}$. We use a cosine schedule to reduce the learning rate from $2\times10^{-3}$ to $6\times10^{-5}$ and clip the gradient norm at 1. To match the first planning query, we set initial motion to zero during validation and select the checkpoint with the lowest change prediction loss at step 25.

\textbf{Planning.} We initialize CEM~\citep{rubinstein2004cross} with actions from the training window that best matches the current configuration and desired change. If the initial 25-step plan falls short, we remeasure the remaining change and plan up to 15 steps ahead. We execute five actions before measuring again. CEM samples 300 sequences per iteration for the initial plan and 60 for each correction, keeping the best $10\%$ in both cases. We run 30 iterations on PushT and 10 on the other tasks. See Appendix~\ref{app:cj-implementation} for details.

\begin{table*}[t]
    \centering
    \caption{\textbf{Visual goal-conditioned planning success (\%).} We report published results for the baselines and the mean $\pm$ standard deviation across runs for ChangeJEPA. The highest success rate in each column is highlighted in bold.}
    \label{tab:planning-success}
    \setlength{\tabcolsep}{3pt}
    \newcommand{\plansd}[1]{\,{\scriptstyle\pm\,#1}}
    \begin{tabular*}{\textwidth}{@{\extracolsep{\fill}}l|ccccc@{}}
        \toprule
        Method & TwoRoom & PushT & Reacher & Cube & Avg. \\
        \midrule
        PLDM~\citep{sobal2026learning} & $97.00$ & $78.00$ & $78.00$ & $65.00$ & $79.50$ \\
        DINO-WM~\citep{zhou2024dino} & $\mathbf{100.00}$ & $74.00$ & $79.00$ & $86.00$ & $84.75$ \\
        LeWM~\citep{maes2026leworldmodel} & $87.00$ & $96.00$ & $86.00$ & $74.00$ & $85.75$ \\
        Fast-LeWM~\citep{gao2026fast} & $98.00$ & $96.00$ & $88.00$ & $80.00$ & $90.50$ \\
        Delta-JEPA~\citep{zhang2026delta} & $\mathbf{100.00}$ & $89.07$ & $81.33$ & $79.27$ & $87.42$ \\
        Res-JEPA~\citep{resjepa} & $\mathbf{100.00}$ & $89.40$ & $84.00$ & $\textbf{95.40}$ & $92.20$ \\
        \midrule
        \textbf{ChangeJEPA (Ours)} & $99.78\plansd{0.34}$ & $\mathbf{96.89}\plansd{1.00}$ & $\mathbf{100.00}\plansd{0.00}$ & $94.56\plansd{1.42}$ & $\mathbf{97.81}\plansd{0.29}$ \\
        \bottomrule
    \end{tabular*}
\end{table*}

\section{Experiments}
\label{sec:experiments}

\subsection{Main Results}
\label{sec:main-results}

As shown in Table~\ref{tab:planning-success}, ChangeJEPA achieves the highest mean planning success rate across the four tasks at 97.81\%, 5.61 percentage points above the 92.20\% reported by Res-JEPA. It ranks first on PushT and Reacher with success rates of 96.89\% and 100\%, respectively. The largest gain occurs on Reacher, where ChangeJEPA outperforms Fast-LeWM by 12 percentage points while using only the predicted shoulder and elbow rotations to score each candidate plan. On TwoRoom and Cube, ChangeJEPA remains within one percentage point of the best reported results.

\subsection{Ablation Studies}
\label{sec:ablations}

\begin{table}[t]
    \centering
    \caption{\textbf{Component ablation.} We report mean planning success (\%) across four tasks. The first row corresponds to our reproduction of LeWM with its original planner.}
    \label{tab:component-ablation}
    \newcommand{\ablstd}[1]{\,{\scriptstyle\pm\,#1}}
    \begin{tabular*}{\columnwidth}{@{\extracolsep{\fill}}cccc@{}}
        \toprule
        Train & Plan & Feedback & Avg. \\
        \midrule
        -- & -- & -- & $83.72\ablstd{1.84}$ \\
        $\checkmark$ & -- & -- & $89.83\ablstd{0.81}$ \\
        $\checkmark$ & $\checkmark$ & -- & $90.72\ablstd{0.48}$ \\
        $\checkmark$ & $\checkmark$ & $\checkmark$ & $\mathbf{97.81}\ablstd{0.29}$ \\
        \bottomrule
    \end{tabular*}
\end{table}

\textbf{Key Components Ablation.} To investigate how each component of ChangeJEPA contributes to planning performance, we progressively introduce geometric changes into training, plan evaluation, and execution feedback. Starting from LeWM, we first introduce change supervision (\emph{Train}), then evaluate candidate plans by matching predicted and desired changes (\emph{Plan}), and finally update the remaining change from visual observations after execution (\emph{Feedback}). As shown in Table~\ref{tab:component-ablation}, change supervision alone improves mean success from $83.72\%$ to $89.83\%$, and planning in change space further improves it to $90.72\%$. The largest improvement comes from execution feedback, bringing the success rate to $97.81\%$. This suggests that explicitly measuring the remaining change allows the planner to correct discrepancies between predicted and realized motion.

% \begin{table*}[t]
%     \centering
%     \caption{\textbf{Ablation of prediction targets.} We report planning success (\%) across four environments. Target denotes the quantity predicted by the world model, and Score denotes the representation space in which CEM evaluates candidate plans. The highest mean in each column is highlighted in bold.}
%     \label{tab:target-ablation}
%     \setlength{\tabcolsep}{3pt}
%     \newcommand{\ablstd}[1]{\,{\scriptstyle\pm\,#1}}
%     \begin{tabular*}{\textwidth}{@{\extracolsep{\fill}}llccccc@{}}
%         \toprule
%         Target & Score & TwoRoom & PushT & Reacher & Cube & Avg. \\
%         \midrule
%         Feature & Feature & $\mathbf{100.00}\ablstd{0.00}$ & $46.56\ablstd{9.09}$ & $99.78\ablstd{0.34}$ & $94.89\ablstd{1.87}$ & $85.31\ablstd{2.21}$ \\
%         Feature~$\Delta$ & Feature & $99.44\ablstd{0.66}$ & $72.22\ablstd{4.75}$ & $99.33\ablstd{1.63}$ & $\mathbf{95.89}\ablstd{0.89}$ & $91.72\ablstd{1.69}$ \\
%         \midrule
%         \textbf{Change} & Change & $99.78\ablstd{0.34}$ & $\mathbf{96.89}\ablstd{1.00}$ & $\mathbf{100.00}\ablstd{0.00}$ & $94.56\ablstd{1.42}$ & $\mathbf{97.81}\ablstd{0.29}$ \\
%         \bottomrule
%     \end{tabular*}
% \end{table*}
\begin{figure}[t]
    \centering
    \includegraphics[width=\columnwidth]{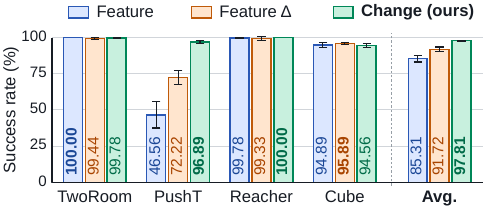}
    \caption{\textbf{Prediction target ablation.} Bars show mean planning success. Error bars indicate one standard deviation.}
    \label{fig:target-ablation}
\end{figure}

\textbf{Different Prediction Targets Ablation.} To investigate whether the benefits of change prediction arise from residual learning alone, we compare three prediction targets under a common experimental setting (Figure~\ref{fig:target-ablation}): future embeddings (\emph{Feature}), feature residuals (\emph{Feature~$\Delta$}), and geometric changes (\emph{Change}). Following Res-JEPA~\citep{resjepa}, we train the \emph{Feature~$\Delta$} baseline to predict the difference between the future and initial visual embeddings. Predicting feature residuals improves mean planning success from $85.31\%$ to $91.72\%$. Under the same planning budget, \emph{Change} further improves success to $97.81\%$, outperforming feature residuals by $6.09$ percentage points. The advantage is particularly pronounced on PushT, suggesting that the choice of representation in which changes are expressed is crucial for effective planning.
% Interestingly, the performance gap is concentrated on PushT, where success increases from $46.56\%$ to $72.22\%$ and further to $96.89\%$. On the other three tasks, all variants differ by at most $1.33$ percentage points. 
% These results suggest that explicitly representing task-relevant geometric changes is particularly beneficial for planning under complex contact dynamics.

\subsection{Further Analysis}

% \begin{table}[t]
%     \centering
%     \caption{\textbf{Data efficiency.} Mean planning success (\%) across four tasks. Both methods use the same training subsets and test pairs.}
%     \label{tab:data-efficiency}
%     \begin{tabular*}{\columnwidth}{@{\extracolsep{\fill}}lcc@{}}
%         \toprule
%         Training data & LeWM & ChangeJEPA \\
%         \midrule
%         $10\%$  & $62.50 \pm 1.20$ & $\mathbf{95.69} \pm 0.37$ \\
%         $25\%$  & $77.78 \pm 2.12$ & $\mathbf{96.69} \pm 0.34$ \\
%         $50\%$  & $81.72 \pm 0.77$ & $\mathbf{97.33} \pm 0.57$ \\
%         $75\%$  & $82.50 \pm 0.83$ & $\mathbf{97.69} \pm 0.43$ \\
%         $100\%$ & $83.72 \pm 1.84$ & $\mathbf{97.81} \pm 0.29$ \\
%         \bottomrule
%     \end{tabular*}
% \end{table}

\begin{figure}[t]
    \centering
    \includegraphics[width=\columnwidth]{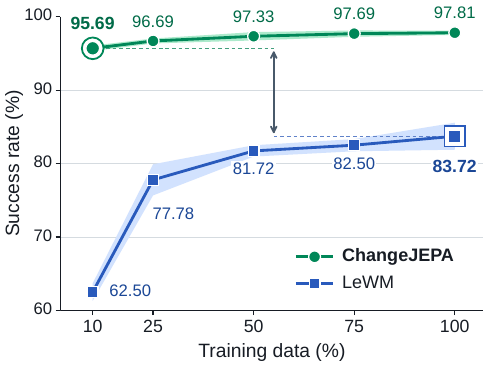}
    \caption{\textbf{Data efficiency.} Mean planning success across four tasks using identical training subsets and test pairs. Shaded bands show one standard deviation.}
    \label{fig:data-efficiency}
\end{figure}

\begin{table}[t]
    \centering
    \caption{\textbf{Parameter counts (M) and time to first plan (ms).} For ChangeJEPA, \emph{Updated} excludes encoder pretraining.}
    \label{tab:planning-efficiency}
    \setlength{\tabcolsep}{2pt}
    \begin{tabular*}{\columnwidth}{@{\extracolsep{\fill}}l|cccc@{}}
        \toprule
        Model & Total & Predictor & Updated & Time \\
        \midrule
        LeWM & $18.035$ & $11.584$ & $18.035$ & $919.4 \pm 128.6$ \\
        ChangeJEPA & $\mathbf{6.546}$ & $\mathbf{0.096}$ & $\mathbf{0.096}$ & $\mathbf{232.5} \pm 32.2$ \\
        \bottomrule
    \end{tabular*}
\end{table}

\textbf{Does predicting changes improve efficiency?} To assess data efficiency, we vary the fraction of available training transitions from $10\%$ to $100\%$, applying the same restriction to encoder pretraining, predictor training, and action library construction. As shown in Figure~\ref{fig:data-efficiency}, reducing the training data by $90\%$ decreases mean success by only $2.12$ percentage points for ChangeJEPA, compared with $21.22$ for LeWM. Remarkably, ChangeJEPA trained on just $10\%$ of the data outperforms LeWM trained on the full dataset ($95.69\%$ vs.\ $83.72\%$). We further examine parameter efficiency and inference time in Table~\ref{tab:planning-efficiency}. Predicting only two to six scalars per horizon allows ChangeJEPA to employ a lightweight recurrent predictor with less than $1\%$ of LeWM's predictor parameters, reducing the total model size by $63.7\%$. This compact predictor is particularly advantageous for planning, where CEM repeatedly evaluates hundreds of candidate action sequences. ChangeJEPA reduces the time to generate the first plan from $919.4$ to $232.5$\,ms, achieving a $3.95\times$ speedup.

\begin{table}[t]
    \centering
    \caption{\textbf{Action ranking accuracy (\%).} Pair measures agreement with the simulator on pairs with unequal final goal errors. Top-1 counts any minimum-error sequence as correct.}
    \label{tab:action-ranking}
    \small
    \setlength{\tabcolsep}{1.25pt}
    \newcommand{\ranksd}[1]{\,{\scriptstyle\pm#1}}
    \begin{tabular*}{\columnwidth}{@{\extracolsep{\fill}}l|cccc@{}}
        \toprule
        & \multicolumn{2}{c}{PushT} & \multicolumn{2}{c}{Reacher} \\
        \cmidrule(lr){2-3}\cmidrule(lr){4-5}
        Model & Pair & Top-1 & Pair & Top-1 \\
        \midrule
        LeWM & $77.94\ranksd{0.17}$ & $95.31\ranksd{0.00}$ & $85.58\ranksd{0.37}$ & $64.58\ranksd{4.77}$ \\
        Pose & $86.32\ranksd{0.09}$ & $97.92\ranksd{0.81}$ & $93.36\ranksd{0.20}$ & $65.36\ranksd{0.64}$ \\
        ChangeJEPA & $\mathbf{86.79}\ranksd{0.11}$ & $\mathbf{98.18}\ranksd{0.64}$ & $\mathbf{94.59}\ranksd{0.14}$ & $\mathbf{67.45}\ranksd{2.30}$ \\
        \bottomrule
    \end{tabular*}
\end{table}

\textbf{Does predicting changes improve action ranking?} To isolate the ability of world models to evaluate candidate plans from the search procedure, we ask LeWM, a direct pose predictor (\emph{Pose}), and ChangeJEPA to rank the same $12$ action sequences at each of $64$ initial states per task. As shown in Table~\ref{tab:action-ranking}, ChangeJEPA achieves the highest accuracy across both metrics. Compared with LeWM, ChangeJEPA improves pairwise ranking accuracy by $8.85$ and $9.01$ percentage points on PushT and Reacher, respectively, while improving Top-1 accuracy by $2.87$ points on both tasks. These results suggest that predicting task-relevant changes helps world models better distinguish the consequences of alternative actions.

\begin{table}[t]
\centering
\caption{\textbf{Counterfactual action selection on PushT.} We fix the predictor weights and vary only the scoring rule.}
\label{tab:cj-order}
\small
\renewcommand{\arraystretch}{1.12}
\newcommand{\ordersd}[1]{\,{\scriptstyle\pm#1}}
\begin{tabular*}{\columnwidth}{@{\extracolsep{\fill}}lcc@{}}
\toprule
Metric (\%) & Feature score & Change score \\
\midrule
Accuracy (both goals) & $61.97\ordersd{2.19}$ & $\mathbf{90.24}\ordersd{0.75}$ \\
Exclusive wins & $\phantom{0}1.69\ordersd{0.36}$ & $\mathbf{29.97}\ordersd{2.05}$ \\
\bottomrule
\end{tabular*}
\end{table}

\textbf{Does change scoring improve counterfactual action selection?} We investigate whether a world model can distinguish the consequences of executing the same actions in different orders and adapt its preference when the goal changes. We split each 25-step PushT action sequence into five blocks and simulate different permutations of the first four from the same initial state, keeping the last fixed. We retain $14{,}057$ pairs across $109$ starts where the pusher endpoints differ by at most one pixel but the T-block endpoints differ by at least ten. For each pair $(A,B)$, we use their respective final images as goals $g_A$ and $g_B$. A pair is solved only if the model prefers $A$ for $g_A$ and reverses its preference for $g_B$. As shown in Table~\ref{tab:cj-order}, with \emph{identical model weights} and no search or feedback, switching from feature matching to change matching alone raises accuracy from $61.97\%$ to $90.24\%$. This substantial gain of \textbf{28.27 percentage points} suggests that explicitly scoring predicted changes helps world models distinguish the task-relevant consequences of alternative actions.

\begin{table}[t]
    \centering
    \caption{\textbf{Zero-shot planning success (\%)} across four tasks. One Dis. and Four Dis. denote the number of moving distractors.}
    \label{tab:visual-generalization}
    \setlength{\tabcolsep}{2.5pt}
    \newcommand{\gensd}[1]{\,{\scriptstyle\pm#1}}
    \resizebox{\columnwidth}{!}{%
        \begin{tabular}{@{}l|cccc@{}}
            \toprule
            Model & Clean & Recolor & One Dis. & Four Dis. \\
            \midrule
            LeWM & $83.72\gensd{1.84}$ & $42.89\gensd{1.99}$ & $52.22\gensd{2.92}$ & $32.72\gensd{4.88}$ \\
            ChangeJEPA & $\mathbf{97.81}\gensd{0.29}$ & $\mathbf{50.69}\gensd{0.69}$ & $\mathbf{75.44}\gensd{0.89}$ & $\mathbf{51.97}\gensd{0.53}$ \\
            \bottomrule
        \end{tabular}%
    }
\end{table}

\begin{figure*}[t]
    \centering
    \begin{minipage}[t]{0.48\textwidth}
        \centering
        \includegraphics[width=\linewidth]{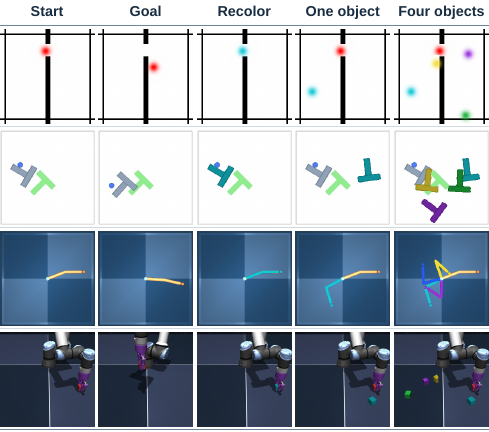}
        \caption{\textbf{Visual perturbations for zero-shot generalization.} The last three columns illustrate recoloring and the addition of one or four moving distractors. Each perturbation is applied to all observations and the goal image.}
        \label{fig:visual-shifts}
    \end{minipage}\hfill
    \begin{minipage}[t]{0.48\textwidth}
        \centering
        \includegraphics[width=\linewidth]{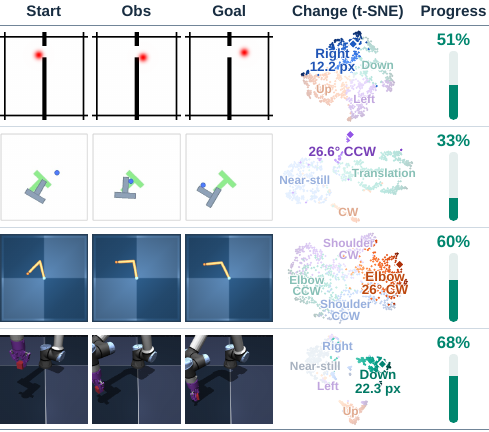}
        \caption{\textbf{Visualizing predicted changes.} We project five-step predictions using t-SNE and color them by observed motion. Diamonds mark the predictions for the displayed examples. Bars indicate progress toward the goal.}
        \label{fig:predicted-changes}
    \end{minipage}
\end{figure*}

\begin{figure}[t]
    \centering
    \includegraphics[width=\columnwidth]{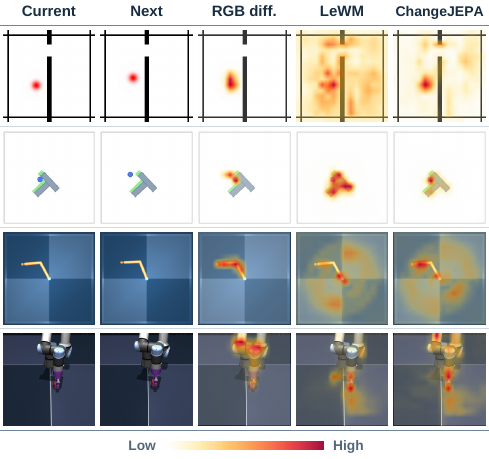}
    \caption{Prediction sensitivity to patch occlusion.}
    \label{fig:heatmap}
\end{figure}

\textbf{Does predicting changes improve visual generalization?} To evaluate generalization beyond the training distribution, we introduce visual perturbations by recoloring task-relevant objects or adding moving distractors while preserving the underlying dynamics (Figure~\ref{fig:visual-shifts}). We evaluate both models without additional training. As shown in Table~\ref{tab:visual-generalization}, ChangeJEPA consistently outperforms LeWM, with its advantage increasing from $14.09$ percentage points on clean observations to $23.22$ and $19.25$ points with one and four distractors, respectively. These results suggest that explicitly predicting task-relevant changes improves robustness to irrelevant motion. However, both models remain sensitive to changes in object appearance.

\textbf{Does ChangeJEPA capture physical changes?} To investigate whether the learned predictions correspond to actual physical motion, we visualize ChangeJEPA's five-step predictions using t-SNE and color each point according to the dominant motion measured from RGB observations. As shown in Figure~\ref{fig:predicted-changes}, predictions naturally group by movement direction in TwoRoom and Cube. In PushT, translations and clockwise and counterclockwise rotations occupy distinct regions. In Reacher, predictions further distinguish shoulder and elbow rotations even when they share the same direction. These visualizations provide qualitative evidence that ChangeJEPA captures both \emph{what moves} and \emph{how it moves}.

\textbf{Which visual regions drive prediction?} To examine whether change supervision directs the model toward regions that undergo motion, we occlude individual patches of the current observation and measure the resulting change in each model's five-step prediction. We compare the resulting sensitivity maps with the observed RGB differences (Figure~\ref{fig:heatmap}). In PushT, the pusher moves away from a nearly stationary T-block. LeWM remains sensitive across the block, whereas ChangeJEPA concentrates its sensitivity around the pusher. In TwoRoom, ChangeJEPA is most sensitive to the moving agent while retaining sensitivity to the stationary doorway. These examples illustrate how supervising only changes can focus prediction on moving entities while preserving the ability to exploit static visual context.

\section{Conclusion}

In this work, we revisit what a world model needs to predict for effective planning. We show theoretically that, for a class of geometric planning tasks, expressing future outcomes and goals through their respective changes preserves plan costs and rankings. Building on this insight, we introduce ChangeJEPA, a world model that learns and plans in the same space of task-relevant changes. Our results across four visual control environments demonstrate that predicting only two to six scalars per horizon can support competitive planning performance. These findings suggest that explicitly identifying what changes under actions offers a promising direction for learning compact and effective world models.

\section*{Impact Statement}

This work aims to advance embodied intelligence by making visual planning more data-efficient and computationally accessible. In real-world environments, imperfect visual perception may occasionally lead agents to misjudge the consequences of their actions. We are optimistic that continued advances in embodied intelligence will help agents overcome these limitations and operate more reliably in everyday settings.

\section*{AI Disclosure Statement}

We used generative AI tools, including ChatGPT and Codex, to assist with literature exploration, mathematical derivations, and code development. The authors independently reviewed and verified the mathematical arguments, experimental implementations, reported results, and references. The authors take full responsibility for the scientific content and integrity of this work.

% \newpage
\bibliography{example_paper}

@article{lecun2022path,
  title={A path towards autonomous machine intelligence},
  author={LeCun, Yann},
  journal={Open Review},
  volume={62},
  number={1},
  pages={1--62},
  year={2022},
  url={https://openreview.net/pdf?id=BZ5a1r-kVsf}
}

@article{chua2018deep,
  title={Deep reinforcement learning in a handful of trials using probabilistic dynamics models},
  author={Chua, Kurtland and Calandra, Roberto and McAllister, Rowan and Levine, Sergey},
  journal={Advances in neural information processing systems},
  volume={31},
  year={2018}
}

@misc{shen2026configwm,
      title={World Models with Configurable Perception},
      author={Yijun Shen and Delong Chen and Xianming Hu and Kai Zhang and Pascale Fung},
      year={2026},
      eprint={2610.27914},
      archivePrefix={arXiv},
      primaryClass={cs.CV},
      url={https://arxiv.org/abs/2610.27914},
}

@misc{yao2026dronewam,
      title={DroneWAM: Efficient World Action Model for Drone Visual Navigation}, 
      author={Liang Yao and Fan Liu and Hongbo Lu and Wei Xu and Jianyu Jiang and Yijun Shen and Chuanyi Zhang and Pai Peng},
      year={2026},
      eprint={2609.33148},
      archivePrefix={arXiv},
      primaryClass={cs.CV},
      url={https://arxiv.org/abs/2609.33148}, 
}

@misc{lu2026dawn,
      title={The DAWN of World-Action Interactive Models}, 
      author={Hongbo Lu and Liang Yao and Chenghao He and Haoyu Wang and Xiang Gu and Xianfei Li and Wenlong Liao and Tao He and Pai Peng},
      year={2026},
      eprint={2605.11550},
      archivePrefix={arXiv},
      primaryClass={cs.CV},
      url={https://arxiv.org/abs/2605.11550}, 
}

@article{huang2026pointworld,
  title={Pointworld: Scaling 3d world models for in-the-wild robotic manipulation},
  author={Huang, Wenlong and Chao, Yu-Wei and Mousavian, Arsalan and Liu, Ming-Yu and Fox, Dieter and Mo, Kaichun and Fei-Fei, Li},
  journal={arXiv preprint arXiv:2601.03782},
  year={2026}
}

@inproceedings{finn2017deep,
  title={Deep visual foresight for planning robot motion},
  author={Finn, Chelsea and Levine, Sergey},
  booktitle={2017 IEEE international conference on robotics and automation (ICRA)},
  pages={2786--2793},
  year={2017},
  organization={IEEE}
}

@article{yan2026forward,
  title={Is Forward Prediction Enough? Physical State Grounding for JEPA World Models},
  author={Yan, Haodong and Zhu, Jiaguan and Jia, Mingyuan and Yin, Ruiqing and He, Junjie and Zhong, Zhide and Li, Junfeng and Lu, Jinxuan and Li, Hengtao and Zhang, Tianran and others},
  journal={arXiv preprint arXiv:2608.06799},
  year={2026}
}

@article{toso2026learning,
  title={Learning invariant visual representations for planning with joint-embedding predictive world models},
  author={Toso, Leonardo F and Shadunts, Davit and Lu, Yunyang and Sharma, Nihal and Zhan, Donglin and Nguyen, Nam H and Anderson, James},
  journal={arXiv preprint arXiv:2602.18639},
  year={2026}
}

@article{liu2026temporally,
  title={Temporally Centered SIGReg Improves Multi-Task LeWorldModel Learning: From Analysis to Method},
  author={Liu, Chang and Suo, Fei and Jin, Yanzhou and Iwasawa, Yusuke and Matsuo, Yutaka and Zhu, Yaonan},
  journal={arXiv preprint arXiv:2607.26924},
  year={2026}
}

@misc{resjepa,
      title={Res-JEPA: Residual Prediction for Latent World Modeling}, 
      author={Dongao Cai and Bohan Hou and Jiahua Dong and Jiuning Gu and Xianjing Han and Na Zheng and Jianfei Yang and Xuemeng Song},
      year={2026},
      eprint={2612.30832},
      archivePrefix={arXiv},
      primaryClass={cs.RO},
      url={https://arxiv.org/abs/2612.30832}, 
}

@article{maes2026leworldmodel,
  title={Leworldmodel: Stable end-to-end joint-embedding predictive architecture from pixels},
  author={Maes, Lucas and Lidec, Quentin Le and Scieur, Damien and LeCun, Yann and Balestriero, Randall},
  journal={arXiv preprint arXiv:2603.19312},
  year={2026}
}

@article{terver2025drives,
  title={What Drives Success in Physical Planning with Joint-Embedding Predictive World Models?},
  author={Terver, Basile and Yang, Tsung-Yen and Ponce, Jean and Bardes, Adrien and LeCun, Yann},
  journal={arXiv preprint arXiv:2512.24497},
  year={2025}
}

@book{rubinstein2004cross,
  title={The cross-entropy method: a unified approach to combinatorial optimization, Monte-Carlo simulation, and machine learning},
  author={Rubinstein, Reuven Y and Kroese, Dirk P},
  volume={133},
  year={2004},
  publisher={Springer}
}

@article{chi2025diffusion,
  title={Diffusion policy: Visuomotor policy learning via action diffusion},
  author={Chi, Cheng and Xu, Zhenjia and Feng, Siyuan and Cousineau, Eric and Du, Yilun and Burchfiel, Benjamin and Tedrake, Russ and Song, Shuran},
  journal={The International Journal of Robotics Research},
  volume={44},
  number={10-11},
  pages={1684--1704},
  year={2025},
  publisher={Sage Publications Sage UK: London, England}
}

@inproceedings{park2025ogbench,
  title={Ogbench: Benchmarking offline goal-conditioned rl},
  author={Park, Seohong and Frans, Kevin and Eysenbach, Benjamin and Levine, Sergey},
  booktitle={International Conference on Learning Representations},
  volume={2025},
  pages={94937--94982},
  year={2025}
}

@article{sobal2026learning,
  title={Learning from reward-free offline data: A case for planning with latent dynamics models},
  author={Sobal, Uladzislau and Zhang, Wancong and Cho, Kyunghyun and Balestriero, Randall and Rudner, Tim GJ and LeCun, Yann},
  journal={Advances in Neural Information Processing Systems},
  volume={38},
  pages={43905--43941},
  year={2026}
}

@article{assran2025v,
  title={V-jepa 2: Self-supervised video models enable understanding, prediction and planning},
  author={Assran, Mido and Bardes, Adrien and Fan, David and Garrido, Quentin and Howes, Russell and Muckley, Matthew and Rizvi, Ammar and Roberts, Claire and Sinha, Koustuv and Zholus, Artem and others},
  journal={arXiv preprint arXiv:2506.09985},
  year={2025}
}

@article{ha2018world,
  title={World models},
  author={Ha, David and Schmidhuber, J{\"u}rgen},
  journal={arXiv preprint arXiv:1803.10122},
  volume={2},
  number={3},
  pages={440},
  year={2018}
}

@inproceedings{hafner2019learning,
  title={Learning latent dynamics for planning from pixels},
  author={Hafner, Danijar and Lillicrap, Timothy and Fischer, Ian and Villegas, Ruben and Ha, David and Lee, Honglak and Davidson, James},
  booktitle={International conference on machine learning},
  pages={2555--2565},
  year={2019},
  organization={PMLR}
}

@article{hafner2019dream,
  title={Dream to control: Learning behaviors by latent imagination},
  author={Hafner, Danijar and Lillicrap, Timothy and Ba, Jimmy and Norouzi, Mohammad},
  journal={arXiv preprint arXiv:1912.01603},
  year={2019}
}

@article{hansen2022temporal,
  title={Temporal difference learning for model predictive control},
  author={Hansen, Nicklas and Wang, Xiaolong and Su, Hao},
  journal={arXiv preprint arXiv:2203.04955},
  year={2022}
}

@inproceedings{assran2023self,
  title={Self-supervised learning from images with a joint-embedding predictive architecture},
  author={Assran, Mahmoud and Duval, Quentin and Misra, Ishan and Bojanowski, Piotr and Vincent, Pascal and Rabbat, Michael and LeCun, Yann and Ballas, Nicolas},
  booktitle={Proceedings of the IEEE/CVF conference on computer vision and pattern recognition},
  pages={15619--15629},
  year={2023}
}

@article{bardes2024v,
  title={V-jepa: Latent video prediction for visual representation learning},
  author={Bardes, Adrien and Garrido, Quentin and Ponce, Jean and Chen, Xinlei and Rabbat, Michael and LeCun, Yann and Assran, Mido and Ballas, Nicolas},
  year={2024}
}

@article{zhou2024dino,
  title={Dino-wm: World models on pre-trained visual features enable zero-shot planning},
  author={Zhou, Gaoyue and Pan, Hengkai and LeCun, Yann and Pinto, Lerrel},
  journal={arXiv preprint arXiv:2411.04983},
  year={2024}
}

@article{chen2025vl,
  title={Vl-jepa: Joint embedding predictive architecture for vision-language},
  author={Chen, Delong and Shukor, Mustafa and Moutakanni, Theo and Chung, Willy and Yu, Jade and Kasarla, Tejaswi and Bang, Yejin and Bolourchi, Allen and LeCun, Yann and Fung, Pascale},
  journal={arXiv preprint arXiv:2512.10942},
  year={2025}
}

@article{fan2026reswam,
  title={ResWAM: Learning What Changes, Not What Stays, for World-Action Models},
  author={Fan, Chongyu and Liu, Gaowen and Kompella, Ramana Rao and Corso, Jason and Liu, Sijia},
  journal={arXiv preprint arXiv:2611.19559},
  year={2026}
}

@article{gao2026fast,
  title={Fast LeWorldModel},
  author={Gao, Yuntian and Xu, Xiangyu},
  journal={arXiv preprint arXiv:2606.26217},
  year={2026}
}

@article{zhang2026delta,
  title={Delta-JEPA: Learning Action-Sensitive World Models via Latent Difference Decoding},
  author={Zhang, Zhenghao and Wang, Yuanxiang and Guan, Zhenyu and Yang, Yujia and Shi, Bingkang and Zong, Tianyu and Yi, Hongzhu and Chao, Guoqing and Chen, Xingchen and Yang, Tiankun and others},
  journal={arXiv preprint arXiv:2606.31232},
  year={2026}
}

@article{qiu2026ad,
  title={AD-WM: Action-discriminative world models for counterfactual model predictive control},
  author={Qiu, Jiabin and Chen, Zixuan and Cao, Hongye and Shi, Jieqi and Huo, Jing and Gao, Yang},
  journal={arXiv preprint arXiv:2609.30264},
  year={2026}
}
\bibliographystyle{icml2027}

%%%%%%%%%%%%%%%%%%%%%%%%%%%%%%%%%%%%%%%%%%%%%%%%%%%%%%%%%%%%%%%%%%%%%%%%%%%%%%%
%%%%%%%%%%%%%%%%%%%%%%%%%%%%%%%%%%%%%%%%%%%%%%%%%%%%%%%%%%%%%%%%%%%%%%%%%%%%%%%
% APPENDIX
%%%%%%%%%%%%%%%%%%%%%%%%%%%%%%%%%%%%%%%%%%%%%%%%%%%%%%%%%%%%%%%%%%%%%%%%%%%%%%%
%%%%%%%%%%%%%%%%%%%%%%%%%%%%%%%%%%%%%%%%%%%%%%%%%%%%%%%%%%%%%%%%%%%%%%%%%%%%%%%
\newpage
\appendix
\onecolumn
% ChangeJEPA | Appendix body. Use once after \appendix and \onecolumn.
% Requires the existing paper's lemma, remark and proof environments, amsmath,
% amssymb and booktabs. Keep the existing main-text labels for the two propositions and five equations.
% LaTeX numbers the tables automatically. Source comments refer to the experiment report.
\section{Proofs and Supporting Lemmas}
\label{app:proofs}

\subsection{Proof of Proposition~\ref{prop:main}}

\begin{proof}
\emph{Part (i).} Fix the observation history $\mathcal I$ and the goal. Conditional determinism makes the scored geometries and $J(u)$ well defined for each candidate $u$, even if several physical trajectories are compatible with the same observations. The left inverse recovers $R_{q_0}(\Delta_h)=q_h$ at every scored time and $R_{q_0}(\Delta_g)=q_g$. Substitution gives
\[
 F(Z_u,\Delta_g)
 =\ell\bigl((R_{q_0}(\Delta_h))_{h\in\mathcal T},R_{q_0}(\Delta_g)\bigr)
 =\ell\bigl((q_h)_{h\in\mathcal T},q_g\bigr)
 =J(u).
\]
The composition is measurable. Pointwise equality preserves all cost differences, including ties, and the set of minimizers. This argument applies to any representation that recovers the scored geometry at a fixed anchor.

\emph{Part (ii).} For every $h\in\mathcal T$, the common metric on changes gives $d_\Delta(\Delta_h,\Delta_g)=d(q_h,q_g)$. Applying the same temporal aggregation to these equalities yields
\[
 F_\Delta(Z_u,\Delta_g)=\operatorname{Agg}\bigl((d_\Delta(\Delta_h,\Delta_g))_{h\in\mathcal T}\bigr)
 =\operatorname{Agg}\bigl((d(q_h,q_g))_{h\in\mathcal T}\bigr)=J(u).
\]
The score uses $q_0$ only through the changes. The predictor may still need the initial configuration and its surroundings to determine which changes an action will produce.
\end{proof}

\begin{remark}[Monotone rescaling and squared distances]
\label{rem:monotone}
A strictly increasing function $\phi$ applied to the final cost preserves rankings and minimizers. For scores built from time selection and finite nested minima and maxima, applying $\phi$ to each distance gives the same result as applying it to the final score. This follows from $\min_i\phi(x_i)=\phi(\min_i x_i)$ and the analogous identity for maxima. In particular, squaring nonnegative distances preserves the rankings of the terminal and window scores used here. The numerical costs change, and the same argument need not hold for sums of distances.
\end{remark}

\subsection{Proof of Proposition~\ref{prop:stability} and Tightness}

\begin{proof}
Fix a nonempty evaluated set $\mathcal E\subseteq\mathcal V$ of finite size. For each $u\in\mathcal V$, insert the score of the true changes between the predicted and true costs. The triangle inequality gives
\[
\begin{aligned}
 |\widehat J(u)-J(u)|
 &\le \bigl|\widetilde F(\widehat Z_u,\widehat\Delta_g)-\widetilde F(Z_u,\Delta_g)\bigr|
     +\bigl|\widetilde F(Z_u,\Delta_g)-C_g(\tau(u))\bigr|\\
 &\le L_\Delta d_Z(\widehat Z_u,Z_u)+L_g d_G(\widehat\Delta_g,\Delta_g)+\rho_{\mathcal V}
 \le \eta_{\mathcal V}.
\end{aligned}
\]
Choose $u^\star_{\mathcal E}\in\arg\min_{u\in\mathcal E}J(u)$. Since $\widehat u$ minimizes $\widehat J$ on $\mathcal E$,
\[
 J(\widehat u)\le\widehat J(\widehat u)+\eta_{\mathcal V}
 \le\widehat J(u^\star_{\mathcal E})+\eta_{\mathcal V}
 \le J(u^\star_{\mathcal E})+2\eta_{\mathcal V}.
\]
Subtracting $\inf_{u\in\mathcal V}J(u)$ gives the claimed bound $2\eta_{\mathcal V}+\gamma_{\mathcal E}$. Relative to all actions, we obtain
\[
 J(\widehat u)-\inf_{u\in\mathcal A^H}J(u)
 \le 2\eta_{\mathcal V}+\gamma_{\mathcal E}
 +\left(\inf_{u\in\mathcal V}J(u)-\inf_{u\in\mathcal A^H}J(u)\right).
\]
The error bound holds uniformly over $\mathcal V$, so this argument also covers an adaptively sampled pool contained in $\mathcal V$. Finally, $\widehat J(b)-\widehat J(a)\ge J(b)-J(a)-2\eta_{\mathcal V}$, which is positive whenever the true gap exceeds $2\eta_{\mathcal V}$.
\end{proof}

\paragraph{Sharpness of the factor $2$.}
Let $\mathcal E=\mathcal V=\{a,b\}$ and consider the one-dimensional cost $|x-g|$ with no proxy error. Set $e=\varepsilon+\varepsilon_g>0$, $g=0$, $\widehat g=\varepsilon_g$, $x_a=0$, and $x_b=2e-\delta$ for $0<\delta<e$. Take $\widehat x_a=-\varepsilon$ and $\widehat x_b=x_b-\varepsilon$. The predicted costs are $e$ and $e-\delta$, respectively. The planner selects $b$ and incurs regret $2e-\delta$. As $\delta\downarrow0$, the regret approaches $2\eta_{\mathcal V}=2e$.

\paragraph{What the bound covers in CEM.}
During replanning, the controller selects the best sequence sampled across iterations. The initial search returns the mean of the final elite set. For any returned sequence $u_c\in\mathcal V$, define its excess predicted cost
\[
 \xi_c=\max\left\{0,\ \widehat J(u_c)-\min_{u\in\mathcal E}\widehat J(u)\right\}.
\]
Replacing the middle inequality in the proof by $\widehat J(u_c)\le\widehat J(u^\star_{\mathcal E})+\xi_c$ gives $J(u_c)-\inf_{\mathcal V}J\le2\eta_{\mathcal V}+\gamma_{\mathcal E}+\xi_c$. The best sampled sequence has $\xi_c=0$. The elite mean may lie outside the sampled pool and have a positive gap. Each bound concerns one planning query. It does not directly bound the success rate of a closed-loop execution.

\subsection{Temporal Aggregation, Squared Costs, and Success Thresholds}

\begin{lemma}[Stability of temporal selection]
\label{lem:temporal}
Write $e_h=d_\Delta(z_h,d)$ and equip change trajectories with $d_\infty(z,z')=\max_{h\in\mathcal T}d_\Delta(z_h,z'_h)$. Any score $F$ formed from the $e_h$ by time selection and finite nested minima and maxima satisfies
\[
 |F(z,d)-F(z',d')|\le d_\infty(z,z')+d_\Delta(d,d').
\]
\end{lemma}
\begin{proof}
The reverse triangle inequality bounds every $|e_h-e'_h|$ by the right-hand side. If each entry of a vector changes by at most $b$, both its minimum and its maximum change by at most $b$. Applying this fact at each operation proves the claim.
\end{proof}

\textbf{Application to replanning.} For $\mathcal T=\{1,\ldots,H\}$ and $1\le w\le H$, the score $\min_{1\le s\le H-w+1}\max_{0\le j<w}e_{s+j}$ is at most $r$ precisely when some $w$ consecutive steps lie within radius $r$ of the goal. In Eq.~\eqref{eq:cj-refine}, the model interpolates between block endpoints. The error term must cover every scored step, including the discrepancy between interpolated and actual motion within each block. Endpoint accuracy alone does not bound this discrepancy.

\begin{lemma}[Squared distances on a bounded domain]
\label{lem:square}
Let $e=d_\infty(z,z')+d_\Delta(d,d')$. If both sets of per-step distances are bounded by $R$, the score formed from their squares changes by at most $2Re$. If only the true distances are bounded by $R$, the bound becomes $2Re+e^2$.
\end{lemma}
\begin{proof}
For corresponding distances $a,b$, we have $|a-b|\le e$. The identity $|a^2-b^2|=|a-b|(a+b)$ gives the first bound for $a,b\le R$. When only $a\le R$ is known, $b\le R+e$ gives the second. Minima and maxima preserve both bounds.
\end{proof}

\textbf{Threshold decisions.} For a continuous score $F$ and threshold $r$, if $|\widehat F-F|\le\eta_{\mathcal V}$ and $|F-r|>\eta_{\mathcal V}$, then $\mathbf 1\{\widehat F\le r\}=\mathbf 1\{F\le r\}$. This conclusion requires the threshold to apply to the same score or a correspondingly transformed score.

\subsection{When Do Changes Determine the Cost?}
\label{app:cost-fibers}

Fix a goal and a trajectory set $\Omega$. There exists a function $f_g$ on $\Phi(\Omega)$ with $C_g=f_g\circ\Phi$ if and only if
\[
 \Phi(\tau)=\Phi(\tau')\ \Longrightarrow\ C_g(\tau)=C_g(\tau')\qquad(\tau,\tau'\in\Omega).
 \tag{FC}
\]
Necessity follows by substitution. For sufficiency, assign each descriptor $z$ the cost of any trajectory with $\Phi(\tau)=z$. Condition (FC) makes this choice immaterial. Proposition~\ref{prop:main}(i) additionally gives a measurable construction under its stated assumptions.

If two trajectories in $\Omega_{\mathcal V}$ have identical descriptors but costs $c_1\ne c_2$, a single score $v$ must serve both. Since $|c_1-c_2|\le |c_1-v|+|c_2-v|$, every such proxy incurs $\rho_{\mathcal V}\ge |c_1-c_2|/2$. This lower bound requires an actual pair of indistinguishable trajectories with unequal costs in the reference set.

\section{Geometric Instantiations Across Task Domains}
\label{app:geometry}

Table~\ref{tab:instantiations} separates exact geometric scoring from agreement with the simulator. Within a planning query, we fix the visible goal coordinates and the weights in Eq.~\eqref{eq:cj-cost}. The weighted distance is a metric on the selected coordinates with positive weights and a pseudometric on the full vector if some coordinates are ignored.

\begin{table}[!htbp]
\centering
\caption{\textbf{What does change matching preserve?} The two counts give the numbers of supervised and scored coordinates before visibility masking.}
\label{tab:instantiations}
\small
\setlength{\tabcolsep}{4pt}
\renewcommand{\arraystretch}{1.15}
\begin{tabular}{@{}p{.12\linewidth}p{.30\linewidth}p{\dimexpr.58\linewidth-4\tabcolsep\relax}@{}}
\toprule
Task & Changes & Scope of the equivalence \\
\midrule
TwoRoom & Agent displacement ($2/2$) & Exact for planar distances with fixed weights. Walls constrain the motion that is feasible. \\
\addlinespace
PushT & Pusher and block displacements, block rotation ($5/5$) & Exact for a product distance on position and orientation. A weighted pose distance can rank plans differently from shape overlap. \\
\addlinespace
Reacher & Shoulder and elbow rotations ($2/2$) & Exact for circular angular errors. A bounded joint requires care when comparing wrapped and interval distances. \\
\addlinespace
Cube & Image displacement and log scale of cube and gripper ($6/3$) & Exact for the measured cube coordinates. Inferring physical distance in 3D requires additional information. \\
\bottomrule
\end{tabular}
\end{table}

\textbf{TwoRoom.} For a fixed linear scaling $W$, $\|W(\Delta_h-\Delta_g)\|_2=\|W(q_h-q_g)\|_2$. Thus $\rho_{\mathcal V}=0$ for a true cost defined by this distance with the same temporal aggregation. A wall may block a proposed displacement, so its location still matters to the predictor.

\textbf{PushT.} Write $g_h=(R_{\theta_h},t_h)\in SE(2)$ for the block pose and $\Delta\theta_h=\operatorname{wrap}(\theta_h-\theta_0)$. The translation terms cancel as in TwoRoom. With $d_{\mathbb S^1}(a,b)=|\operatorname{wrap}(a-b)|$, we also have $d_{\mathbb S^1}(\Delta\theta_h,\Delta\theta_g)=d_{\mathbb S^1}(\theta_h,\theta_g)$. Consequently, any fixed weighted product distance on the pusher and block positions and the block angle is preserved. Squaring it gives the setting of Lemma~\ref{lem:square}.

Rigid motions preserve the area of a shape $P$. Writing $G_h=g_0^{-1}g_h$ and $G_g=g_0^{-1}g_g$ gives $\operatorname{IoU}(g_hP,g_gP)=\operatorname{IoU}(P,G_h^{-1}G_gP)$. This identity describes an alternative overlap score. If the planner uses pose error and the evaluator uses overlap, Proposition~\ref{prop:stability} retains the discrepancy between the two costs.

\textbf{Reacher.} The angular identity holds for each periodic joint. For a bounded joint in $[-\theta_{\max},\theta_{\max}]$ with $\theta_{\max}<\pi$, the wrapped distance agrees with the interval distance when $|\theta_h-\theta_g|\le\pi$. For larger separations the wrapped distance is at least $2\pi-2\theta_{\max}$, so a threshold below this value excludes spurious matches caused by wrapping.

For an alternative Cartesian endpoint cost, one can reconstruct joint configurations at a known anchor and apply forward kinematics $f$. In a planar chain with relative joint angles and link lengths $\ell_i$, the norm of Jacobian column $j$ is at most $\sum_{i=j}^m\ell_i$. The Frobenius norm then gives a Lipschitz bound $L=(\sum_{j=1}^m(\sum_{i=j}^m\ell_i)^2)^{1/2}$ under the Euclidean product of joint distances.

\textbf{Cube.} A normalized image point $x=((u-c_x)/f_x,(v-c_y)/f_y)$ and depth $Z>0$ give the spatial point $P=(Zx,Z)$. Its lateral displacement from the goal is
\[
 Z_hx_h-Z_gx_g=Z_h(x_h-x_g)+x_g(Z_h-Z_g).
\]
This expression depends on depth and the goal's location in the image. ChangeJEPA scores the projected center and apparent scale of the cube. Partial occlusion can produce identical measurements at different depths. If these yield identical scored trajectories with different physical costs, the lower bound in Appendix~\ref{app:cost-fibers} applies.

For comparison, suppose a calibrated camera observes an unoccluded frontoparallel face of fixed size, so that $\sqrt{S_h}\propto 1/Z_h$. Then $\Delta s_h=\tfrac12\log(S_h/S_0)$ gives $Z_h=Z_0\exp(-\Delta s_h)$. For $0<Z_h,\widehat Z_h\le Z_{\max}$, $\|x_h\|_2\le B$ and $\max\{|\Delta s_h|,|\widehat{\Delta s}_h|\}\le M_s$, the triangle inequality and the mean value theorem yield
\[
\begin{aligned}
 \|\widehat P_h-P_h\|_2
 &\le Z_{\max}\|\widehat x_h-x_h\|_2+\sqrt{B^2+1}\,|\widehat Z_h-Z_h|,\\
 |\widehat Z_h-Z_h|
 &\le e^{M_s}\bigl(Z_0|\widehat{\Delta s}_h-\Delta s_h|+|\widehat Z_0-Z_0|\bigr).
\end{aligned}
\]
The implemented Cube cost uses the image measurements directly and requires no depth reconstruction.

\section{Information Available to the Planner and Stochastic Dynamics}
\label{app:stochastic}

\textbf{Shared information.} Proposition~\ref{prop:main} fixes the information available to the planner. To see why this matters, consider $q_0=0$, $q_g=1$, $u\in\{-1,1\}$ and $q_1=Su$, where $S$ is an unobserved, equally likely sign independent of the observation history. Both actions have expected squared cost $2$ given that history. A planner that observes $S$ selects $u=S$ and achieves zero cost. The gap disappears if previous observations reveal $S$.

\begin{remark}[Extension to stochastic dynamics]
\label{rem:stochastic}
A conditional mean can lose information relevant to a nonlinear cost. For a zero goal, a deterministic zero displacement and a displacement equally likely to be $-1$ or $1$ both have mean zero, but their expected squared costs are $0$ and $1$.

Fix $\mathcal I$ and an identifiable goal. Write $\nu_u$ for the conditional \emph{joint} law of the scored changes and $J(u)=\mathbb E[C_g(\tau)\mid\mathcal I,u]$. If the identity in Proposition~\ref{prop:main} holds almost surely, integrating the exact score against $\nu_u$ preserves $J(u)$. For an approximate predictor, define
\[
 \widehat J(u)=\int\widetilde F(z,\widehat\Delta_g)\,\widehat\nu_u(dz),\qquad
 \rho_{\mathcal V}^{\mathrm{st}}=\sup_{u\in\mathcal V}
 \left|J(u)-\int\widetilde F(z,\Delta_g)\,\nu_u(dz)\right|.
\]
Assume finite costs in expectation, finite first moments in $d_Z$, and the Lipschitz condition of Proposition~\ref{prop:stability} on both supports and goals. Apply it inside the integral for any coupling of $\widehat\nu_u$ and $\nu_u$, then minimize the expected trajectory distance over couplings. This gives the Wasserstein bound
\[
 |\widehat J(u)-J(u)|\le\rho_{\mathcal V}^{\mathrm{st}}+L_\Delta W_1^{d_Z}(\widehat\nu_u,\nu_u)+L_g\varepsilon_g.
\]
A uniform bound gives the same selection guarantee for expected costs. A multi-step goal test can depend on the joint law.
\end{remark}

\section{Implementation Details}
\label{app:cj-implementation}

\subsection{Data and Change Annotations}
\label{sec:changejepa-data}

\textbf{Trajectory windows.} We hold out all episodes containing test pairs and split the rest by episode into training, validation, and diagnostic sets ($80{:}10{:}10$). Each window has $K=5$ blocks of $b=5$ actions. We use strides of five steps for training and 25 for validation, including the last complete window of each episode. We apply $M$ to the $224\times224$ frames at steps $0,5,10,15,20,25$. Eq.~\eqref{eq:cj-change} gives five targets relative to the start, restricted to coordinates visible at both endpoints.

\textbf{TwoRoom.} For an 8-bit RGB image, let $r(x)=R(x)-\max\{G(x),B(x)\}$ at pixel $x$ and let $A_t$ contain pixels with $r(x)\ge50$. We locate the agent at the weighted centroid $p_t=\sum_{x\in A_t}r(x)x/\sum_{x\in A_t}r(x)$ whenever the mask is nonempty. The target is $p_t-p_0$ in pixels.

\textbf{PushT.} We retain the largest connected components of the blue pusher and gray-blue block masks. Their centroids are $p_t$ and $c_t$, respectively. For the principal axis $n_t$ of the block mask $A_t$, we resolve the sign by requiring $\sum_{x\in A_t}((x-c_t)^\top n_t)^3>0$, orienting $n_t$ toward the stem. The body origin $p_t^{\mathrm B}=c_t-\lambda n_t$ corrects for the motion of the centroid under rotation, with $\lambda=17.8125$ pixels. This gives
\begin{equation}
 p_t^{\mathrm B}-p_0^{\mathrm B}=(c_t-c_0)-\lambda(n_t-n_0),\qquad
 \Delta\theta_t=\operatorname{wrap}(\theta_t-\theta_0),\qquad
 \theta_t=\operatorname{atan2}(n_{t,y},n_{t,x}).
 \label{eq:cj-pusht}
\end{equation}
Together with $p_t-p_0$, these quantities give the five coordinates used for both supervision and goal matching.

\textbf{Reacher.} We retain pixels with $R>158$ and $R-B>64$ and fit two connected links using the known shoulder location and projected link lengths. We search over directions at $1^\circ$ resolution, rewarding mask support along the two centerlines and penalizing unexplained foreground pixels. We reject fits with less than $85\%$ of the sampled centerline points in the mask. Given absolute counterclockwise link directions $\alpha_t$ and $\beta_t$, we set $q_t=(\alpha_t,\operatorname{wrap}(\beta_t-\alpha_t))$ and wrap differences in both coordinates to $[-\pi,\pi)$.

\textbf{OGBench-Cube.} We segment the red cube and purple gripper separately and retain the largest connected component of each mask if it contains at least eight pixels. For object $j$, let $p_t^j$ be the centroid and $S_t^j$ the visible pixel count. We concatenate the two changes for supervision and retain only the cube coordinates in the goal cost,
\begin{equation}
 \Delta^j_{0\to t}=\bigl(p_t^j-p_0^j,\tfrac12\log(S_t^j/S_0^j)\bigr),\qquad
 \Delta_{0\to t}=(\Delta^{\mathrm{cube}}_{0\to t},\Delta^{\mathrm{gripper}}_{0\to t}).
 \label{eq:cj-cube}
\end{equation}
The factor $1/2$ converts the log area ratio to the log ratio of apparent linear sizes.

\subsection{Model Architecture}
\label{sec:changejepa-architecture}

\textbf{Visual and action encoders.} A 12-layer ViT-Tiny with $14\times14$ patches encodes the initial image. We use the projected class token as the image embedding. The action encoder processes the five standardized actions in temporal order. Both embeddings have dimension 192. We standardize each embedding, clip it to $[-6,6]$, and apply trainable MLPs of widths $192\!\to\!32\!\to\!12$ for vision and $192\!\to\!24\!\to\!8$ for actions, with a SiLU activation between linear layers.

\textbf{Geometric inputs.} We standardize positions and log scales, encode angles using their sines and cosines, and include relative object positions in PushT and Cube. We impute missing initial coordinates with their training means and provide the initial visibility mask $v_0$. We recompute the geometric inputs from the predicted configuration after each block while holding the image embedding and $v_0$ fixed.

\textbf{Change predictor.} We concatenate the geometric inputs, projected embeddings, previous increment, cumulative change, recurrent memory, ordered actions, and their block mean. An MLP with hidden widths 192, 192, and 128 and SiLU activations outputs a motion vector $r_k$ and a 32-dimensional memory update $m_k$. A zero-initialized linear map $B$ connects the flattened standardized actions $x_k$ directly to the motion output. The update in Eq.~\eqref{eq:cj-rollout} is
\begin{equation}
 z_k=r_k+Bx_k,\qquad \widehat\delta_k=\boldsymbol{\sigma}\odot z_k,\qquad h_k=(z_k,\tanh(m_k)).
 \label{eq:cj-update}
\end{equation}
The vector $\boldsymbol{\sigma}$ contains the training standard deviations of one-block increments. We use the same scales to normalize the previous increment and cumulative change at the predictor input. Including both projection heads, we train 92,354 parameters in TwoRoom and Reacher, 96,611 in PushT, and 101,448 in Cube. These counts exclude the frozen modules.

\subsection{Training Details}
\label{sec:changejepa-training}

\textbf{Initialization.} We train LeWM for 10 epochs per task with the released code and freeze its image encoder, image projector, and action encoder. We replace its dynamics predictor and train the new predictor and projection heads from scratch using Eq.~\eqref{eq:cj-loss}.

\textbf{Motion history.} We estimate the previous increment from the current image and the image five steps earlier, using zero when unavailable or at the first query. We drop history with probability $0.5$ during training and initialize memory to zero.

\textbf{Optimization.} We train for 40 epochs on one NVIDIA L20 GPU with AdamW, a batch size of 512, and weight decay $5\times10^{-4}$. We reduce the learning rate from $2\times10^{-3}$ to $6\times10^{-5}$ on a cosine schedule and clip the gradient norm at 1. We average the smooth $\ell_1$ loss with threshold $0.2$ over valid coordinates at all five horizons. We select the checkpoint with the lowest validation loss at step 25 with zero initial motion.

\subsection{Planning Details}
\label{app:cj-search}

\textbf{Retrieval.} We index 25-step training segments with fully observed endpoints using the training stride and final-window rule. Let $\phi(q,\Delta)$ concatenate standardized descriptors of the initial configuration and change. For current geometry $q_0$ and desired change $\Delta_g$, we retrieve
\begin{equation}
 i^\star\in\arg\min_i\bigl\|\phi(q_0,\Delta_g)-\phi(q_0^{(i)},\Delta^{(i)})\bigr\|_2^2.
 \label{eq:cj-retrieval}
\end{equation}
The retrieved actions initialize the mean of the first CEM search. Corrective searches start at zero mean in normalized action space. In the prediction-target comparison, all three variants share this retrieval procedure.

\textbf{CEM and scoring.} The initial search starts with standard deviation $0.5$ and keeps the best 30 of 300 candidates per iteration. Each correction starts with standard deviation $1.0$ and keeps the best six of 60. We run 30 iterations per search for PushT and 10 elsewhere. Before squaring the errors in Eq.~\eqref{eq:cj-cost}, we multiply PushT angular errors in radians by 25 and Cube log-scale errors by 16. Only coordinates visible in both the current and goal images receive positive weight. If no scored coordinate is available, the geometric cost ties all candidates.

\textbf{Execution.} The initial search uses terminal cost and executes the mean action sequence of the final elite set for up to 25 steps. If the goal remains unmet, we measure the remaining change from the latest observation and the goal. At query time $\tau_r$ we plan for $H_r=\min\{15,50-\tau_r\}$ steps, interpolate between block endpoints along the shorter arc for angles, and use $w=3$ in Eq.~\eqref{eq:cj-refine}. We execute the first five actions of the best sequence sampled across all iterations. This permits at most five corrections within the 50-step budget.

\subsection{Evaluation Protocol}
\label{app:cj-eval}

\textbf{Test pairs.} Each task has 150 held-out start--goal pairs separated by 25 recorded actions. We reset the simulator to the start and supply the goal image. Success requires reaching the environment-defined goal within 50 actions.

\textbf{Splits and uncertainty.} Each of three training splits gives two predictors with different initializations and optimization orders but a shared frozen encoder. We report means and sample standard deviations across six ChangeJEPA fits and three LeWM reproductions on identical test pairs. We average tasks equally within each fit before aggregating across fits. The main comparison uses published baseline results, including $85.75\%$ for LeWM. Our reproduction averages $83.72\%$.

\textbf{Action ranking.} All models score the same 12 sequences at each of 64 starts per task on PushT and Reacher. Pairwise accuracy measures agreement with the simulator on pairs with unequal final goal errors. Top-1 accuracy credits any sequence with minimum error.
\section{Additional Experiments}
\label{app:additional-experiments}

\subsection{Separating the Effects of Scoring and Feedback}
\label{app:cja-ablation}

\textbf{Scoring with a fixed predictor.} We train a joint predictor with the cumulative change loss and an auxiliary feature loss weighted by $0.1$. Switching from feature to change scoring with the same weights raises mean success from $89.83\%$ to $90.72\%$ (Table~\ref{tab:cja-component}). This modest gain masks opposing effects on PushT ($63.00\%$ to $97.22\%$) and Reacher ($99.33\%$ to $72.67\%$). The comparison to LeWM also changes the predictor and search procedure.

% Data source: S9 and S10, p. 8. The shared Plan row appears once.
\begin{table}[!htb]
\centering
\caption{\textbf{Component ablations by task (\%).} The three joint rows use identical weights. Update describes how we obtain the remaining geometric change. LeWM uses its original planner.}
\label{tab:cja-component}
\small
\setlength{\tabcolsep}{1pt}
\renewcommand{\arraystretch}{1.09}
\begin{tabular*}{\linewidth}{@{\extracolsep{\fill}}lllccccc@{}}
\toprule
Predictor & Score & Update & TwoRoom & PushT & Reacher & Cube & Avg. \\
\midrule
LeWM & Feature & --- & $90.44\,{\scriptstyle\pm0.77}$ & $92.89\,{\scriptstyle\pm1.02}$ & $78.00\,{\scriptstyle\pm5.77}$ & $73.56\,{\scriptstyle\pm2.04}$ & $83.72\,{\scriptstyle\pm1.84}$ \\
\midrule
Joint & Feature & --- & $99.67\,{\scriptstyle\pm0.56}$ & $63.00\,{\scriptstyle\pm3.00}$ & $99.33\,{\scriptstyle\pm0.73}$ & $\mathbf{97.33}\,{\scriptstyle\pm0.60}$ & $89.83\,{\scriptstyle\pm0.81}$ \\
Joint & Change & Predicted & $\mathbf{99.89}\,{\scriptstyle\pm0.27}$ & $97.22\,{\scriptstyle\pm0.98}$ & $72.67\,{\scriptstyle\pm1.84}$ & $93.11\,{\scriptstyle\pm1.82}$ & $90.72\,{\scriptstyle\pm0.48}$ \\
Joint & Change & Measured & $\mathbf{99.89}\,{\scriptstyle\pm0.27}$ & $\mathbf{97.44}\,{\scriptstyle\pm0.66}$ & $\mathbf{100.00}\,{\scriptstyle\pm0.00}$ & $94.56\,{\scriptstyle\pm2.17}$ & $\mathbf{97.97}\,{\scriptstyle\pm0.50}$ \\
\midrule
ChangeJEPA & Change & Measured & $99.78\,{\scriptstyle\pm0.34}$ & $96.89\,{\scriptstyle\pm1.00}$ & $\mathbf{100.00}\,{\scriptstyle\pm0.00}$ & $94.56\,{\scriptstyle\pm1.42}$ & $97.81\,{\scriptstyle\pm0.29}$ \\
\bottomrule
\end{tabular*}
\end{table}

\textbf{Updating the remaining goal.} We fix the joint predictor, change score, initial plans, and replanning schedule. Both variants observe new images. Subtracting predicted motion from the remaining target gives $90.72\%$ success. Remeasuring the required change from the latest observation and goal image raises success to $97.97\%$. On Reacher, both solve 447 of 900 trials by step 25. By step 50, they solve 654 and 900 trials, respectively. Reacher accounts for 246 of the 261 additional successes. Training ChangeJEPA without the auxiliary feature loss gives $97.81\%$.

\textbf{Checkpoint selection.} To examine the effect of the training target, we also train the two-headed predictor on future features alone. Selecting checkpoints by feature validation gives $92.56\%$ mean success. Selecting them by the error of the unsupervised motion output gives $83.25\%$. This sensitivity to checkpoint selection complicates comparisons across training objectives.

\subsection{Training Coverage and Search}
\label{app:cja-schedule}

To study the use of the 50-action budget, we replace the second of two 25-step plans with shorter corrections (Table~\ref{tab:cja-schedule}). We then reduce the training stride from 25 to five steps and finally halve the initial CEM standard deviation from $1.0$ to $0.5$.

% Data source: S1, p. 4.
\begin{table}[!htb]
\centering
\caption{\textbf{Planning success under cumulative changes to training and search (\%).} Each row retains all preceding changes. All variants use the frozen encoders and five cumulative targets.}
\label{tab:cja-schedule}
\small
\setlength{\tabcolsep}{3pt}
\renewcommand{\arraystretch}{1.09}
\begin{tabular*}{\linewidth}{@{\extracolsep{\fill}}lccccc@{}}
\toprule
Configuration & TwoRoom & PushT & Reacher & Cube & Avg. \\
\midrule
Two long plans & $99.78\,{\scriptstyle\pm0.54}$ & $88.89\,{\scriptstyle\pm1.17}$ & $88.78\,{\scriptstyle\pm2.84}$ & $86.44\,{\scriptstyle\pm2.41}$ & $90.97\,{\scriptstyle\pm1.27}$ \\
+ Short corrections & $99.78\,{\scriptstyle\pm0.54}$ & $89.33\,{\scriptstyle\pm1.12}$ & $\mathbf{100.00}\,{\scriptstyle\pm0.00}$ & $87.78\,{\scriptstyle\pm1.92}$ & $94.22\,{\scriptstyle\pm0.61}$ \\
+ Denser windows & $\mathbf{100.00}\,{\scriptstyle\pm0.00}$ & $96.67\,{\scriptstyle\pm0.84}$ & $99.89\,{\scriptstyle\pm0.27}$ & $90.00\,{\scriptstyle\pm1.46}$ & $96.64\,{\scriptstyle\pm0.46}$ \\
+ Narrower initial search & $99.78\,{\scriptstyle\pm0.34}$ & $\mathbf{96.89}\,{\scriptstyle\pm1.00}$ & $\mathbf{100.00}\,{\scriptstyle\pm0.00}$ & $\mathbf{94.56}\,{\scriptstyle\pm1.42}$ & $\mathbf{97.81}\,{\scriptstyle\pm0.29}$ \\
\bottomrule
\end{tabular*}
\end{table}

Shorter corrections raise success from $90.97\%$ to $94.22\%$ with fixed predictor weights. Reacher accounts for 101 of the 117 additional successes. The shorter schedule changes the planning horizon, feedback frequency, and allocation of candidates together.

Denser sampling increases both the number of training windows and the number of optimizer updates. PushT benefits most, improving from $89.33\%$ to $96.67\%$. Narrowing the initial search with the same predictor raises Cube success from $90.00\%$ to $94.56\%$, accounting for 41 of the 42 additional successes across tasks.

\clearpage
\subsection{When Does Intermediate Supervision Help?}
\label{app:cja-temporal}

We compare training on the final change alone with training at all five block boundaries. We give both predictors the same initial image and recorded actions for 150 clips per task. At each horizon, we evaluate the normalized mean absolute error against the change measured from the clean RGB frames, using only coordinates with finite targets.

% Data source: S2, p. 4.
\begin{table}[!htb]
\centering
\caption{\textbf{Normalized mean absolute error at each horizon.} We average the four tasks equally. Lower values indicate more accurate predictions on recorded actions.}
\label{tab:cja-horizons}
\small
\setlength{\tabcolsep}{3pt}
\renewcommand{\arraystretch}{1.09}
\begin{tabular*}{\linewidth}{@{\extracolsep{\fill}}lccccc@{}}
\toprule
Supervision & Step 5 & Step 10 & Step 15 & Step 20 & Step 25 \\
\midrule
Endpoint only & $0.157\,{\scriptstyle\pm0.002}$ & $0.173\,{\scriptstyle\pm0.004}$ & $0.183\,{\scriptstyle\pm0.003}$ & $0.176\,{\scriptstyle\pm0.003}$ & $\mathbf{0.178}\,{\scriptstyle\pm0.005}$ \\
Five horizons & $\mathbf{0.113}\,{\scriptstyle\pm0.001}$ & $\mathbf{0.133}\,{\scriptstyle\pm0.002}$ & $\mathbf{0.157}\,{\scriptstyle\pm0.001}$ & $\mathbf{0.168}\,{\scriptstyle\pm0.003}$ & $0.182\,{\scriptstyle\pm0.004}$ \\
\bottomrule
\end{tabular*}
\end{table}

Five targets reduce error through step 20 (Table~\ref{tab:cja-horizons}). The largest early gain occurs on Cube, where the step-5 error falls from $0.177$ to $0.055$. At step 25 the four-task mean is slightly lower with endpoint supervision. Planning success is $97.86\%$ with endpoint supervision and $97.81\%$ with five targets. The clearest benefit of intermediate supervision is more accurate motion prediction early in the rollout.

\subsection{Prediction Targets and Geometric Readout}
\label{app:cja-prediction}

We test how the choice of prediction target affects planning with a fixed search budget. Feature predicts a 192-dimensional future embedding. Feature $\Delta$ predicts a residual that we add to the initial embedding. Both use the same squared distance to the goal embedding, including during replanning. A ridge readout supplies geometric inputs for the next recurrent transition. Change predicts geometric changes directly and compares them with the desired change.

% Data source: Table 3, p. 1.
\begin{table}[!htb]
\centering
\caption{\textbf{Planning success by prediction target (\%).} All variants use the same retrieval procedure and search budget. Both feature variants evaluate distances in embedding space.}
\label{tab:cja-targets}
\small
\setlength{\tabcolsep}{3pt}
\renewcommand{\arraystretch}{1.09}
\begin{tabular*}{\linewidth}{@{\extracolsep{\fill}}llccccc@{}}
\toprule
Target & Score & TwoRoom & PushT & Reacher & Cube & Avg. \\
\midrule
Feature & Feature & $\mathbf{100.00}\,{\scriptstyle\pm0.00}$ & $46.56\,{\scriptstyle\pm9.09}$ & $99.78\,{\scriptstyle\pm0.34}$ & $94.89\,{\scriptstyle\pm1.87}$ & $85.31\,{\scriptstyle\pm2.21}$ \\
Feature $\Delta$ & Feature & $99.44\,{\scriptstyle\pm0.66}$ & $72.22\,{\scriptstyle\pm4.75}$ & $99.33\,{\scriptstyle\pm1.63}$ & $\mathbf{95.89}\,{\scriptstyle\pm0.89}$ & $91.72\,{\scriptstyle\pm1.69}$ \\
Change & Change & $99.78\,{\scriptstyle\pm0.34}$ & $\mathbf{96.89}\,{\scriptstyle\pm1.00}$ & $\mathbf{100.00}\,{\scriptstyle\pm0.00}$ & $94.56\,{\scriptstyle\pm1.42}$ & $\mathbf{97.81}\,{\scriptstyle\pm0.29}$ \\
\bottomrule
\end{tabular*}
\end{table}

The advantage of predicting geometric changes over feature residuals is largest on PushT ($24.67$ percentage points). On Cube, feature residuals achieve $95.89\%$ and changes achieve $94.56\%$ (Table~\ref{tab:cja-targets}). To examine how much geometry we can recover from each forecast, we also fix the recorded actions and evaluate the final coordinates after 25 steps.

% Data source: S11, p. 8.
\begin{table}[!htb]
\centering
\caption{\textbf{Goal-coordinate errors after 25 recorded actions.} We report normalized mean absolute error over visible goal coordinates. The observed row uses the final frame. Bold identifies the best forecast.}
\label{tab:cja-readout}
\small
\setlength{\tabcolsep}{3pt}
\renewcommand{\arraystretch}{1.09}
\begin{tabular*}{\linewidth}{@{\extracolsep{\fill}}lcccc@{}}
\toprule
Input & TwoRoom & PushT & Reacher & Cube \\
\midrule
Observed embedding & $0.137\,{\scriptstyle\pm0.021}$ & $0.572\,{\scriptstyle\pm0.060}$ & $0.083\,{\scriptstyle\pm0.020}$ & $0.394\,{\scriptstyle\pm0.014}$ \\
\midrule
Feature & $2.018\,{\scriptstyle\pm0.554}$ & $1.903\,{\scriptstyle\pm0.097}$ & $0.782\,{\scriptstyle\pm0.188}$ & $1.472\,{\scriptstyle\pm0.084}$ \\
Feature $\Delta$ & $2.375\,{\scriptstyle\pm0.377}$ & $2.139\,{\scriptstyle\pm0.043}$ & $1.872\,{\scriptstyle\pm0.060}$ & $1.276\,{\scriptstyle\pm0.041}$ \\
Change & $\mathbf{0.072}\,{\scriptstyle\pm0.006}$ & $\mathbf{0.196}\,{\scriptstyle\pm0.011}$ & $\mathbf{0.353}\,{\scriptstyle\pm0.002}$ & $\mathbf{0.107}\,{\scriptstyle\pm0.001}$ \\
\bottomrule
\end{tabular*}
\end{table}

For the observed reference in Table~\ref{tab:cja-readout}, we apply the ridge readout to the embedding of the actual final image. This row covers three encoder fits. The forecast rows cover six predictor fits each. On Reacher, the mean angular error is $1.06^\circ$ for the observed embedding, $9.62^\circ$ for Feature, $22.44^\circ$ for Feature $\Delta$, and $4.10^\circ$ for Change. Feature $\Delta$ nevertheless achieves $99.33\%$ planning success. A feature distance can rank useful plans even when a linear readout recovers joint angles poorly.

\subsection{Data Efficiency and Optimization Budget}
\label{app:cja-data}

To identify which tasks contribute most to the data-efficiency gap, we report results separately for each task and training fraction. We restrict encoder training, predictor fitting, and the retrieval library to the same fraction of the training transitions. The validation and evaluation protocols stay fixed. Within each split and fraction, both change predictors share one frozen encoder checkpoint.

% Data source: S3, p. 5 and Table 4, p. 2.
\begin{table}[!htb]
\centering
\caption{\textbf{Planning success as a function of training data (\%).} Both methods use the same subsets and test pairs. We compute the task average within each fit before summarizing across fits.}
\label{tab:cja-data}
\small
\setlength{\tabcolsep}{3pt}
\renewcommand{\arraystretch}{1.09}
\begin{tabular*}{\linewidth}{@{\extracolsep{\fill}}llccccc@{}}
\toprule
Task & Model & 10\% & 25\% & 50\% & 75\% & 100\% \\
\midrule
TwoRoom & LeWM & $94.89\,{\scriptstyle\pm4.02}$ & $93.78\,{\scriptstyle\pm0.38}$ & $90.44\,{\scriptstyle\pm0.77}$ & $90.67\,{\scriptstyle\pm1.76}$ & $90.44\,{\scriptstyle\pm0.77}$ \\
 & ChangeJEPA & $\mathbf{98.67}\,{\scriptstyle\pm0.84}$ & $\mathbf{99.67}\,{\scriptstyle\pm0.56}$ & $\mathbf{99.78}\,{\scriptstyle\pm0.34}$ & $\mathbf{99.78}\,{\scriptstyle\pm0.54}$ & $\mathbf{99.78}\,{\scriptstyle\pm0.34}$ \\
\addlinespace[2pt]
PushT & LeWM & $16.67\,{\scriptstyle\pm5.21}$ & $70.00\,{\scriptstyle\pm9.82}$ & $89.33\,{\scriptstyle\pm2.91}$ & $89.11\,{\scriptstyle\pm3.01}$ & $92.89\,{\scriptstyle\pm1.02}$ \\
 & ChangeJEPA & $\mathbf{92.33}\,{\scriptstyle\pm1.38}$ & $\mathbf{95.56}\,{\scriptstyle\pm0.54}$ & $\mathbf{96.11}\,{\scriptstyle\pm0.78}$ & $\mathbf{96.67}\,{\scriptstyle\pm1.12}$ & $\mathbf{96.89}\,{\scriptstyle\pm1.00}$ \\
\addlinespace[2pt]
Reacher & LeWM & $72.22\,{\scriptstyle\pm1.02}$ & $75.78\,{\scriptstyle\pm1.02}$ & $75.33\,{\scriptstyle\pm1.76}$ & $78.00\,{\scriptstyle\pm1.15}$ & $78.00\,{\scriptstyle\pm5.77}$ \\
 & ChangeJEPA & $\mathbf{99.89}\,{\scriptstyle\pm0.27}$ & $\mathbf{99.89}\,{\scriptstyle\pm0.27}$ & $\mathbf{100.00}\,{\scriptstyle\pm0.00}$ & $\mathbf{100.00}\,{\scriptstyle\pm0.00}$ & $\mathbf{100.00}\,{\scriptstyle\pm0.00}$ \\
\addlinespace[2pt]
Cube & LeWM & $66.22\,{\scriptstyle\pm1.39}$ & $71.56\,{\scriptstyle\pm1.39}$ & $71.78\,{\scriptstyle\pm1.02}$ & $72.22\,{\scriptstyle\pm1.68}$ & $73.56\,{\scriptstyle\pm2.04}$ \\
 & ChangeJEPA & $\mathbf{91.89}\,{\scriptstyle\pm1.91}$ & $\mathbf{91.67}\,{\scriptstyle\pm1.51}$ & $\mathbf{93.44}\,{\scriptstyle\pm2.44}$ & $\mathbf{94.33}\,{\scriptstyle\pm0.92}$ & $\mathbf{94.56}\,{\scriptstyle\pm1.42}$ \\
\midrule
Avg. & LeWM & $62.50\,{\scriptstyle\pm1.20}$ & $77.78\,{\scriptstyle\pm2.12}$ & $81.72\,{\scriptstyle\pm0.77}$ & $82.50\,{\scriptstyle\pm0.83}$ & $83.72\,{\scriptstyle\pm1.84}$ \\
 & ChangeJEPA & $\mathbf{95.69}\,{\scriptstyle\pm0.37}$ & $\mathbf{96.69}\,{\scriptstyle\pm0.34}$ & $\mathbf{97.33}\,{\scriptstyle\pm0.57}$ & $\mathbf{97.69}\,{\scriptstyle\pm0.43}$ & $\mathbf{97.81}\,{\scriptstyle\pm0.29}$ \\
\bottomrule
\end{tabular*}
\end{table}

At $10\%$ data, the largest gap is on PushT ($92.33\%$ versus $16.67\%$). TwoRoom shows a much smaller difference ($98.67\%$ versus $94.89\%$). Across tasks, increasing the training fraction from $50\%$ to $100\%$ raises ChangeJEPA success by $0.48$ percentage points (Table~\ref{tab:cja-data}).

% Data source: S4, p. 5.
\begin{table}[!htb]
\centering
\caption{\textbf{Controlling the number of updates at 10\% data.} We report planning success (\%) with either the usual number of epochs or the full-data number of updates for the corresponding method.}
\label{tab:cja-updates}
\small
\setlength{\tabcolsep}{3pt}
\renewcommand{\arraystretch}{1.09}
\begin{tabular*}{\linewidth}{@{\extracolsep{\fill}}llcc@{}}
\toprule
Model & Training budget & PushT & Reacher \\
\midrule
LeWM & Fixed epochs & $16.67\,{\scriptstyle\pm5.21}$ & $72.22\,{\scriptstyle\pm1.02}$ \\
 & Matched updates & $68.67\,{\scriptstyle\pm0.00}$ & $74.67\,{\scriptstyle\pm2.67}$ \\
\midrule
ChangeJEPA & Fixed epochs & $\mathbf{92.33}\,{\scriptstyle\pm1.38}$ & $\mathbf{99.89}\,{\scriptstyle\pm0.27}$ \\
 & Matched updates & $\mathbf{94.33}\,{\scriptstyle\pm1.78}$ & $\mathbf{99.89}\,{\scriptstyle\pm0.27}$ \\
\bottomrule
\end{tabular*}
\end{table}

\textbf{Matching optimizer updates.} With fewer examples, holding epochs fixed also reduces the number of updates. We repeat the $10\%$ experiment on PushT and Reacher, matching each method to its own full-data update count (Table~\ref{tab:cja-updates}). We extend native training for LeWM and extend only predictor fitting for ChangeJEPA, keeping the $10\%$ encoder fixed. On PushT, LeWM recovers $52.00$ points and ChangeJEPA gains $2.00$ points. The remaining gap is $25.66$ points. The comparison separates part of the effect of fewer updates from the effect of fewer examples.

\subsection{Training and Planning Costs}
\label{app:cja-time}

Table~\ref{tab:cja-cost} separates LeWM pretraining, one-time RGB measurements, and predictor fitting on cached inputs. We exclude feature caching and action indexing. The action library occupies 25 to 162 MiB on average across fits, depending on the task.

% Data source: S5, p. 5.
\begin{table}[!htb]
\centering
\caption{\textbf{Training costs and time to the first plan.} Updated parameters refer to the ChangeJEPA fitting stage. Pretraining is the cost of training LeWM. The last two columns include image processing and the initial CEM search.}
\label{tab:cja-cost}
\small
\setlength{\tabcolsep}{1pt}
\renewcommand{\arraystretch}{1.09}
\begin{tabular*}{\linewidth}{@{\extracolsep{\fill}}lcccccc@{}}
\toprule
Task & Updated (K) & Pretrain (h) & RGB (s) & Fit (s) & LeWM (ms) & ChangeJEPA (ms) \\
\midrule
TwoRoom & $92.35$ & $3.22\,{\scriptstyle\pm0.04}$ & $28.0$ & $76.3\,{\scriptstyle\pm12.7}$ & $576.3\,{\scriptstyle\pm78.3}$ & $\mathbf{184.9}\,{\scriptstyle\pm29.9}$ \\
PushT & $96.61$ & $8.75\,{\scriptstyle\pm0.14}$ & $176.7$ & $230.1\,{\scriptstyle\pm22.5}$ & $1856.4\,{\scriptstyle\pm469.5}$ & $\mathbf{355.3}\,{\scriptstyle\pm93.4}$ \\
Reacher & $92.35$ & $8.00\,{\scriptstyle\pm0.12}$ & $265.6$ & $205.7\,{\scriptstyle\pm23.8}$ & $630.6\,{\scriptstyle\pm184.4}$ & $\mathbf{204.9}\,{\scriptstyle\pm58.8}$ \\
Cube & $101.45$ & $7.97\,{\scriptstyle\pm0.15}$ & $121.8$ & $204.6\,{\scriptstyle\pm18.1}$ & $614.2\,{\scriptstyle\pm154.8}$ & $\mathbf{185.0}\,{\scriptstyle\pm56.7}$ \\
\midrule
Avg. & $95.69$ & $6.99\,{\scriptstyle\pm0.10}$ & $148.0$ & $179.2\,{\scriptstyle\pm8.5}$ & $919.4\,{\scriptstyle\pm128.6}$ & $\mathbf{232.5}\,{\scriptstyle\pm32.2}$ \\
\bottomrule
\end{tabular*}
\end{table}

We alternate methods on the same start on shared NVIDIA L20 GPUs, discard one warm-up call, and average nine calls per split. Timings include image processing and initial CEM search. PushT requires 30 iterations and shows the largest saving, from $1{,}856.4$ to $355.3$ ms. These times exclude subsequent corrections.

\subsection{Action Order and Scene Dependence on PushT}
\label{app:cja-order}

\textbf{Paired goal choices.} At each of 150 held-out starts, we divide the recorded 25 actions into five blocks. We permute the first four blocks, keep the fifth fixed, and discard the recorded order. This leaves 23 sequences. We compare orders whose pusher and block centers remain in frame. The standard filter requires at most one pixel of separation between pusher endpoints and at least ten pixels between block endpoints. It retains 14,057 pairs across 109 starts. The stricter filter uses $0.5$ and 15 pixels, respectively.

For each pair $(A,B)$, we use the rendered endpoints as goals in turn and score both orders from the same initial image. Pose and ChangeJEPA use the same geometric distance. The feature models use embedding distance. A correct pair requires a strict preference for $A$ given its own goal and for $B$ given the other goal. Ties fail. We average within each start, weight starts equally, and report the mean and sample standard deviation over six fits. An exclusive win occurs when exactly one of the two joint scores solves the pair. There is no search or execution feedback.

% Data source: Figure 4, p. 2 and stricter filter, p. 8.
\begin{table}[!htb]
\centering
\caption{\textbf{Action order and object motion on PushT.} Error measures how accurately the predictor captures the effect of changing the initial scene on block separation. The last two columns require both goal choices to be correct. The two joint rows share a single motion output, whose error is shown once. Dashes indicate unreported or inapplicable entries.}
\label{tab:cja-order}
\small
\setlength{\tabcolsep}{3pt}
\renewcommand{\arraystretch}{1.09}
\begin{tabular*}{\linewidth}{@{\extracolsep{\fill}}llccc@{}}
\toprule
Predictor & Score & Error (px) $\downarrow$ & Standard (\%) $\uparrow$ & Strict (\%) $\uparrow$ \\
\midrule
Additive & --- & $27.17$ & --- & --- \\
\midrule
Feature & Feature & --- & $43.04\,{\scriptstyle\pm6.95}$ & --- \\
Feature $\Delta$ & Feature & --- & $53.82\,{\scriptstyle\pm3.10}$ & $59.53\,{\scriptstyle\pm2.85}$ \\
Pose & Pose & $14.66\,{\scriptstyle\pm0.24}$ & $84.04\,{\scriptstyle\pm1.24}$ & --- \\
ChangeJEPA & Change & $11.91\,{\scriptstyle\pm0.22}$ & $89.21\,{\scriptstyle\pm0.60}$ & $\mathbf{91.95}\,{\scriptstyle\pm1.24}$ \\
\midrule
Joint & Feature & --- & $61.97\,{\scriptstyle\pm2.19}$ & --- \\
Joint & Change & $\mathbf{11.50}\,{\scriptstyle\pm0.42}$ & $\mathbf{90.24}\,{\scriptstyle\pm0.75}$ & --- \\
\bottomrule
\end{tabular*}
\end{table}

\textbf{Does the effect of order depend on the scene?} We match starts one to one across episodes by minimizing total initial pusher distance. For a fixed pair of orders, let $d(s)=p^{\mathrm B}_{25}(s,B)-p^{\mathrm B}_{25}(s,A)$ be the vector between block endpoints at start $s$. We measure the Euclidean error in predicting $d(s)-d(s')$ for matched starts $s,s'$. For an additive predictor $g(s)+h(A)$, the gap $h(B)-h(A)$ is independent of $s$, so this difference is zero.

Table~\ref{tab:cja-order} shows that direct change prediction reduces this error from $14.66$ pixels for Pose to $11.91$ pixels. With the stricter endpoint filter, ChangeJEPA selects both orders correctly on $91.95\%$ of pairs compared with $59.53\%$ for Feature $\Delta$. Holding the joint weights fixed, change scoring improves paired accuracy in all six fits under the standard filter.

\clearpage

\subsection{Visual Perturbations and Measurement Quality}
\label{app:cja-visual}

We modify observations, history, and goals while keeping the task dynamics and success tests fixed. Recoloring assigns the agent, T-block, arm, or cube one of eight hues per episode. We also add moving objects from training trajectories, retaining occlusions. The donor trajectories are identical for both methods. The four-object condition includes the single distractor. Distractors retrace their paths after step 25.

% Data source: S6, p. 6 for interventions. Clean follows the 100 percent column in S3 and Table 4, also consistent with S9.
\begin{table}[h]
\centering
\caption{\textbf{Zero-shot planning success by task (\%).} Recolor changes the appearance of the task object. The last two conditions add moving objects. All variants keep the simulator dynamics and success test fixed.}
\label{tab:cja-shifts}
\small
\setlength{\tabcolsep}{3pt}
\renewcommand{\arraystretch}{1.09}
\begin{tabular*}{\linewidth}{@{\extracolsep{\fill}}llcccc@{}}
\toprule
Task & Model & Clean & Recolor & One distractor & Four distractors \\
\midrule
TwoRoom & LeWM & $90.44\,{\scriptstyle\pm0.77}$ & $54.00\,{\scriptstyle\pm6.43}$ & $73.56\,{\scriptstyle\pm13.47}$ & $48.44\,{\scriptstyle\pm17.21}$ \\
 & ChangeJEPA & $\mathbf{99.78}\,{\scriptstyle\pm0.34}$ & $\mathbf{54.33}\,{\scriptstyle\pm0.37}$ & $\mathbf{98.44}\,{\scriptstyle\pm0.81}$ & $\mathbf{90.11}\,{\scriptstyle\pm0.50}$ \\
\addlinespace[2pt]
PushT & LeWM & $92.89\,{\scriptstyle\pm1.02}$ & $23.11\,{\scriptstyle\pm9.99}$ & $15.33\,{\scriptstyle\pm5.03}$ & $3.11\,{\scriptstyle\pm0.38}$ \\
 & ChangeJEPA & $\mathbf{96.89}\,{\scriptstyle\pm1.00}$ & $\mathbf{40.67}\,{\scriptstyle\pm1.79}$ & $\mathbf{49.22}\,{\scriptstyle\pm2.96}$ & $\mathbf{28.11}\,{\scriptstyle\pm1.15}$ \\
\addlinespace[2pt]
Reacher & LeWM & $78.00\,{\scriptstyle\pm5.77}$ & $26.22\,{\scriptstyle\pm2.04}$ & $49.56\,{\scriptstyle\pm3.42}$ & $14.44\,{\scriptstyle\pm1.39}$ \\
 & ChangeJEPA & $\mathbf{100.00}\,{\scriptstyle\pm0.00}$ & $\mathbf{45.22}\,{\scriptstyle\pm2.08}$ & $\mathbf{70.22}\,{\scriptstyle\pm1.00}$ & $\mathbf{21.44}\,{\scriptstyle\pm1.54}$ \\
\addlinespace[2pt]
Cube & LeWM & $73.56\,{\scriptstyle\pm2.04}$ & $\mathbf{68.22}\,{\scriptstyle\pm1.92}$ & $70.44\,{\scriptstyle\pm0.38}$ & $64.89\,{\scriptstyle\pm3.29}$ \\
 & ChangeJEPA & $\mathbf{94.56}\,{\scriptstyle\pm1.42}$ & $62.56\,{\scriptstyle\pm0.78}$ & $\mathbf{83.89}\,{\scriptstyle\pm0.66}$ & $\mathbf{68.22}\,{\scriptstyle\pm1.31}$ \\
\midrule
Avg. & LeWM & $83.72\,{\scriptstyle\pm1.84}$ & $42.89\,{\scriptstyle\pm1.99}$ & $52.22\,{\scriptstyle\pm2.92}$ & $32.72\,{\scriptstyle\pm4.88}$ \\
 & ChangeJEPA & $\mathbf{97.81}\,{\scriptstyle\pm0.29}$ & $\mathbf{50.69}\,{\scriptstyle\pm0.69}$ & $\mathbf{75.44}\,{\scriptstyle\pm0.89}$ & $\mathbf{51.97}\,{\scriptstyle\pm0.53}$ \\
\bottomrule
\end{tabular*}
\end{table}

ChangeJEPA has higher mean success under all three interventions (Table~\ref{tab:cja-shifts}). With four distractors, success ranges from $21.44\%$ on Reacher to $90.11\%$ on TwoRoom. LeWM retains an advantage on recolored Cube ($68.22\%$ versus $62.56\%$).

% Data source: S7, p. 6.
\begin{table}[h]
\centering
\caption{\textbf{Availability of goal coordinates after recoloring (\%).} Complete is the fraction of pairs with all required coordinates visible in both images. The last two columns give ChangeJEPA success within each group.}
\label{tab:cja-missing}
\small
\setlength{\tabcolsep}{3pt}
\renewcommand{\arraystretch}{1.09}
\begin{tabular*}{\linewidth}{@{\extracolsep{\fill}}lccc@{}}
\toprule
Task & Complete pairs & Success if complete & Success if incomplete \\
\midrule
TwoRoom & $37.33$ & $99.40\,{\scriptstyle\pm0.92}$ & $27.48\,{\scriptstyle\pm0.43}$ \\
PushT & $12.67$ & $85.96\,{\scriptstyle\pm9.22}$ & $34.10\,{\scriptstyle\pm1.42}$ \\
Reacher & $38.00$ & $99.71\,{\scriptstyle\pm0.72}$ & $11.83\,{\scriptstyle\pm3.40}$ \\
Cube & $38.67$ & $87.07\,{\scriptstyle\pm2.11}$ & $47.10\,{\scriptstyle\pm1.32}$ \\
\bottomrule
\end{tabular*}
\end{table}

\textbf{When do measurements remain available?} We group recolored pairs by the availability of all goal coordinates in both images (Table~\ref{tab:cja-missing}). Only $38.00\%$ of Reacher pairs remain complete. Success reaches $99.71\%$ for complete pairs and $11.83\%$ otherwise. This association can reflect changes in both visual features and measurement quality.

% Data source: S8, p. 6.
\begin{table}[H]
\centering
\caption{\textbf{Change prediction under visual perturbations.} We report normalized mean absolute error after 25 recorded actions. Only the input image changes. The reference motion comes from clean observations.}
\label{tab:cja-shift-error}
\small
\setlength{\tabcolsep}{3pt}
\renewcommand{\arraystretch}{1.09}
\begin{tabular*}{\linewidth}{@{\extracolsep{\fill}}lcccc@{}}
\toprule
Task & Clean & Recolor & One distractor & Four distractors \\
\midrule
TwoRoom & $0.072\,{\scriptstyle\pm0.006}$ & $0.536\,{\scriptstyle\pm0.095}$ & $0.236\,{\scriptstyle\pm0.077}$ & $0.394\,{\scriptstyle\pm0.094}$ \\
PushT & $0.196\,{\scriptstyle\pm0.011}$ & $1.744\,{\scriptstyle\pm0.042}$ & $0.908\,{\scriptstyle\pm0.039}$ & $1.479\,{\scriptstyle\pm0.059}$ \\
Reacher & $0.353\,{\scriptstyle\pm0.002}$ & $0.516\,{\scriptstyle\pm0.014}$ & $0.495\,{\scriptstyle\pm0.018}$ & $0.548\,{\scriptstyle\pm0.020}$ \\
Cube & $0.107\,{\scriptstyle\pm0.001}$ & $1.210\,{\scriptstyle\pm0.091}$ & $0.437\,{\scriptstyle\pm0.030}$ & $0.851\,{\scriptstyle\pm0.043}$ \\
\midrule
Avg. & $0.182\,{\scriptstyle\pm0.004}$ & $1.001\,{\scriptstyle\pm0.033}$ & $0.519\,{\scriptstyle\pm0.025}$ & $0.818\,{\scriptstyle\pm0.023}$ \\
\bottomrule
\end{tabular*}
\end{table}

\textbf{Prediction before search.} To measure sensitivity without CEM, we modify the initial observation while keeping the recorded actions and clean target fixed (Table~\ref{tab:cja-shift-error}). Recoloring raises mean terminal error from $0.182$ to $1.001$. PushT shows the largest increase. Adding four distractors yields higher error than adding one on every task.

\clearpage

\subsection{Quantifying Spatial Sensitivity}
\label{app:cja-patches}

To test whether predictions depend on regions that move, we divide 600 clips into five intervals of five actions each. We mask each $14\times14$ patch with the image mean color and measure the root mean square change in LeWM's predicted embedding or ChangeJEPA's standardized forecast on goal coordinates. We fix the actions and ChangeJEPA's geometric inputs and set its motion history to zero.

Let $r$ and $d$ denote the raw $16\times16$ grids of patch responses and mean absolute RGB differences between endpoint frames. For a uniform permutation $\pi$, each entry of $r_\pi$ has expectation $\|r\|_1/256$. For nonzero grids,
\[
 \mathbb E_\pi\bigl[\cos(r_\pi,d)\bigr]=
 \frac{\|r\|_1\|d\|_1}{256\,\|r\|_2\|d\|_2}.
\]

% Data source: S12, p. 14.
\begin{table}[!htb]
\centering
\caption{\textbf{Spatial alignment of prediction sensitivity with RGB differences.} We average cosine similarity over 750 intervals per task. Shuffled gives the expectation under random patch permutations. Bold marks the higher score on the original maps.}
\label{tab:cja-patch}
\small
\setlength{\tabcolsep}{1.5pt}
\renewcommand{\arraystretch}{1.09}
\begin{tabular*}{\linewidth}{@{\extracolsep{\fill}}llccccc@{}}
\toprule
Model & Layout & TwoRoom & PushT & Reacher & Cube & Avg. \\
\midrule
LeWM & Shuffled & $0.116\,{\scriptstyle\pm0.033}$ & $0.054\,{\scriptstyle\pm0.002}$ & $0.135\,{\scriptstyle\pm0.007}$ & $0.187\,{\scriptstyle\pm0.005}$ & $0.123\,{\scriptstyle\pm0.008}$ \\
 & Original & $\mathbf{0.387}\,{\scriptstyle\pm0.188}$ & $0.502\,{\scriptstyle\pm0.009}$ & $\mathbf{0.237}\,{\scriptstyle\pm0.019}$ & $0.331\,{\scriptstyle\pm0.024}$ & $\mathbf{0.364}\,{\scriptstyle\pm0.052}$ \\
\midrule
ChangeJEPA & Shuffled & $0.103\,{\scriptstyle\pm0.023}$ & $0.049\,{\scriptstyle\pm0.003}$ & $0.123\,{\scriptstyle\pm0.008}$ & $0.166\,{\scriptstyle\pm0.004}$ & $0.110\,{\scriptstyle\pm0.006}$ \\
 & Original & $0.360\,{\scriptstyle\pm0.162}$ & $\mathbf{0.522}\,{\scriptstyle\pm0.010}$ & $0.215\,{\scriptstyle\pm0.019}$ & $\mathbf{0.350}\,{\scriptstyle\pm0.017}$ & $0.362\,{\scriptstyle\pm0.045}$ \\
\bottomrule
\end{tabular*}
\end{table}

Both models exceed their shuffled controls on every task (Table~\ref{tab:cja-patch}). ChangeJEPA aligns more closely with RGB differences on PushT and Cube, and LeWM on TwoRoom and Reacher. The means across 3,000 intervals are similar ($0.362$ and $0.364$). On Cube, gripper motion and shadows can dominate the RGB difference even when the cube barely moves.

% \subsection{Failure Analysis}
% \label{app:cja-failures}

% To identify recurring failures, we group the 3,600 trials by start--goal pair. At least one fit fails on 31 of 600 pairs. Four pairs fail across all six fits, one on PushT and three on Cube. Together, these tasks account for 77 of 79 failures (Table~\ref{tab:cja-failures}).

% % Data source: Failure analysis, p. 15. Success counts equal trials minus reported failures.
% \begin{table}[!htb]
% \centering
% \caption{\textbf{Clean planning outcomes.} Each of 150 pairs per task is evaluated once with each of six fits.}
% \label{tab:cja-failures}
% \small
% \setlength{\tabcolsep}{3pt}
% \renewcommand{\arraystretch}{1.09}
% \begin{tabular*}{\linewidth}{@{\extracolsep{\fill}}lccc@{}}
% \toprule
% Task & Trials & Successes & Failures \\
% \midrule
% TwoRoom & $900$ & $898$ & $2$ \\
% PushT & $900$ & $872$ & $28$ \\
% Reacher & $900$ & $900$ & $0$ \\
% Cube & $900$ & $851$ & $49$ \\
% \midrule
% Total & $3{,}600$ & $3{,}521$ & $79$ \\
% \bottomrule
% \end{tabular*}
% \end{table}

% In TwoRoom, the agent remains blocked below the doorway. In PushT, the block overshoots and moves partly out of view. In one recurring Cube failure, all goal coordinates are missing and all plans tie. In the other two, the gripper separates from the cube during correction. Projected errors grow from $6.5$ and $4.8$ pixels at step 25 to $30.7$ and $52.5$ at step 50.

\clearpage
\section{Additional Visualizations}
\label{app:cj-visualizations}

\subsection{Counterfactual Action Selection on PushT}

\begin{figure}[!ht]
    \centering
    \includegraphics[width=\linewidth,height=0.77\textheight,keepaspectratio]{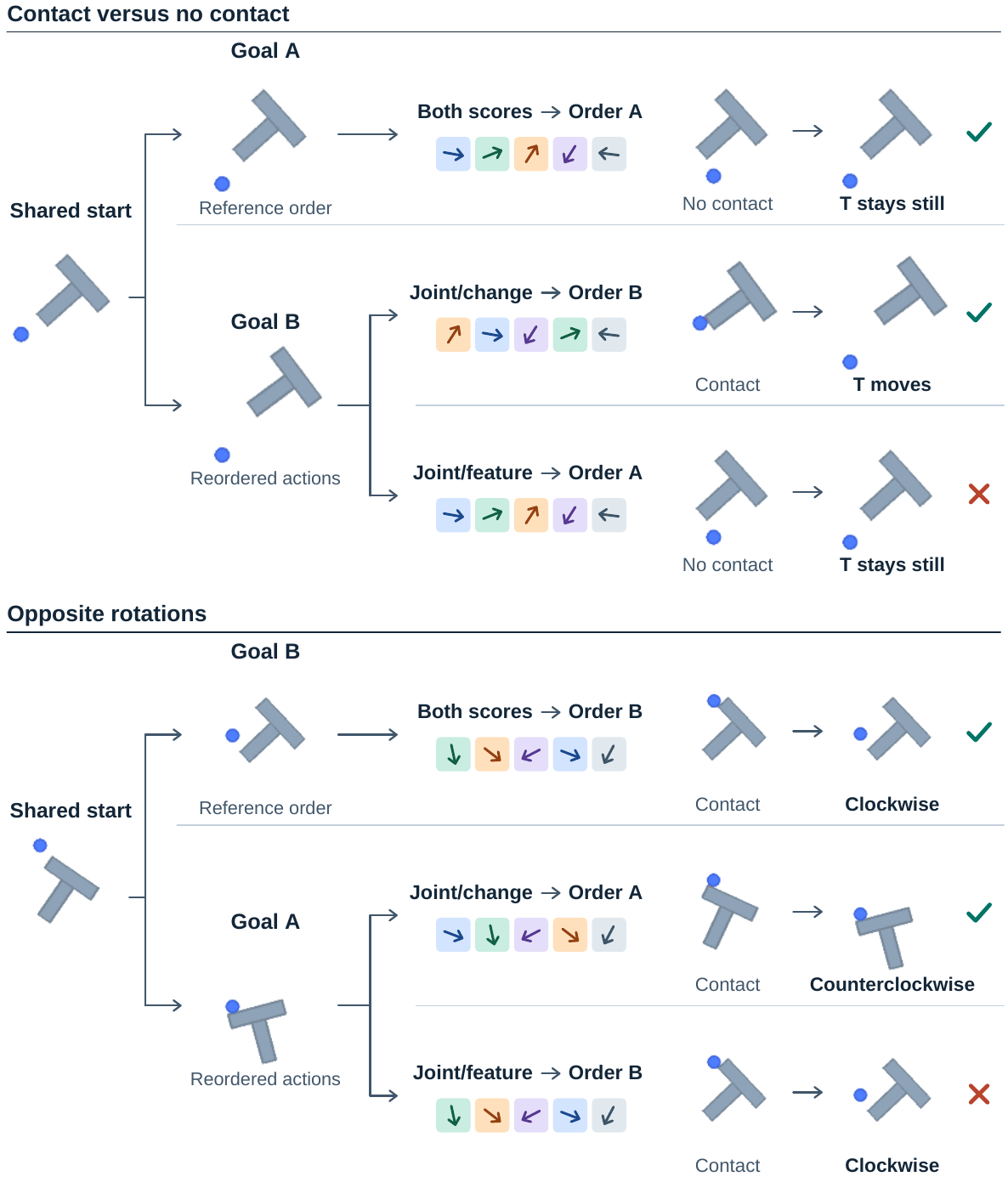}
    \caption{\textbf{How does the preferred action order change with the goal?} Each colored arrow represents a block of five actions. Reordering the same blocks changes whether the pusher makes contact with the T-block (top) or reverses the direction of rotation (bottom). With identical predictor weights, change scoring correctly switches action orders when the goal changes in both examples. Feature scoring retains the same preference within each pair. Table~\ref{tab:cja-order} reports aggregate accuracy.}
    \label{fig:cj-order-cases}
\end{figure}

\clearpage
\subsection{Visual Perturbations}

\begin{figure}[!ht]
    \centering
    \includegraphics[width=\linewidth,height=0.80\textheight,keepaspectratio]{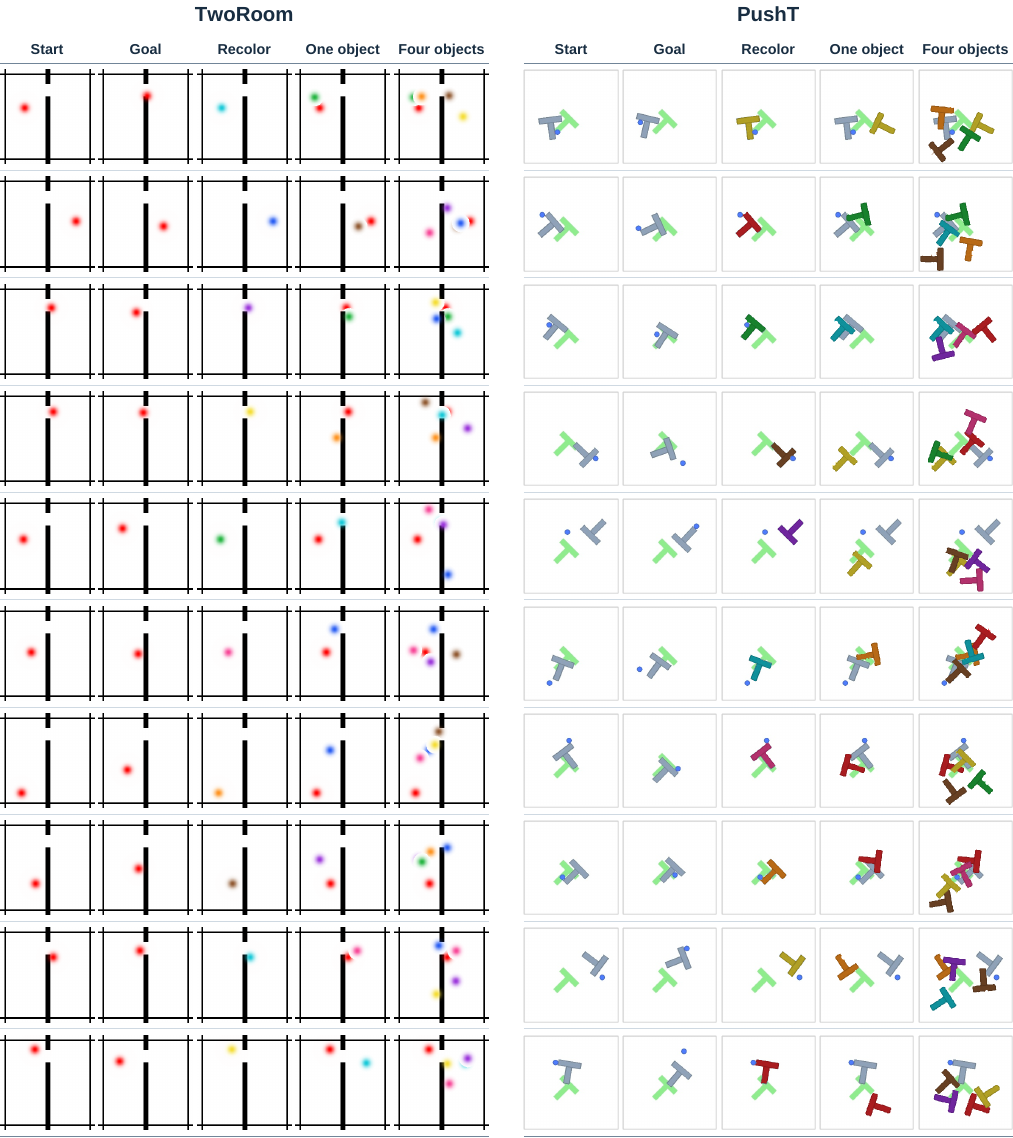}
    \caption{\textbf{Visual perturbations in TwoRoom and PushT.} Each row shows the original start and goal, followed by three perturbed versions of the start image. We recolor the agent or block, or introduce one or four moving distractors. In PushT, the gray-blue block in the goal image specifies the target pose. The green T is part of the background.}
    \label{fig:cj-appearance-1}
\end{figure}

\clearpage
\begin{figure}[!ht]
    \centering
    \includegraphics[width=\linewidth,height=0.84\textheight,keepaspectratio]{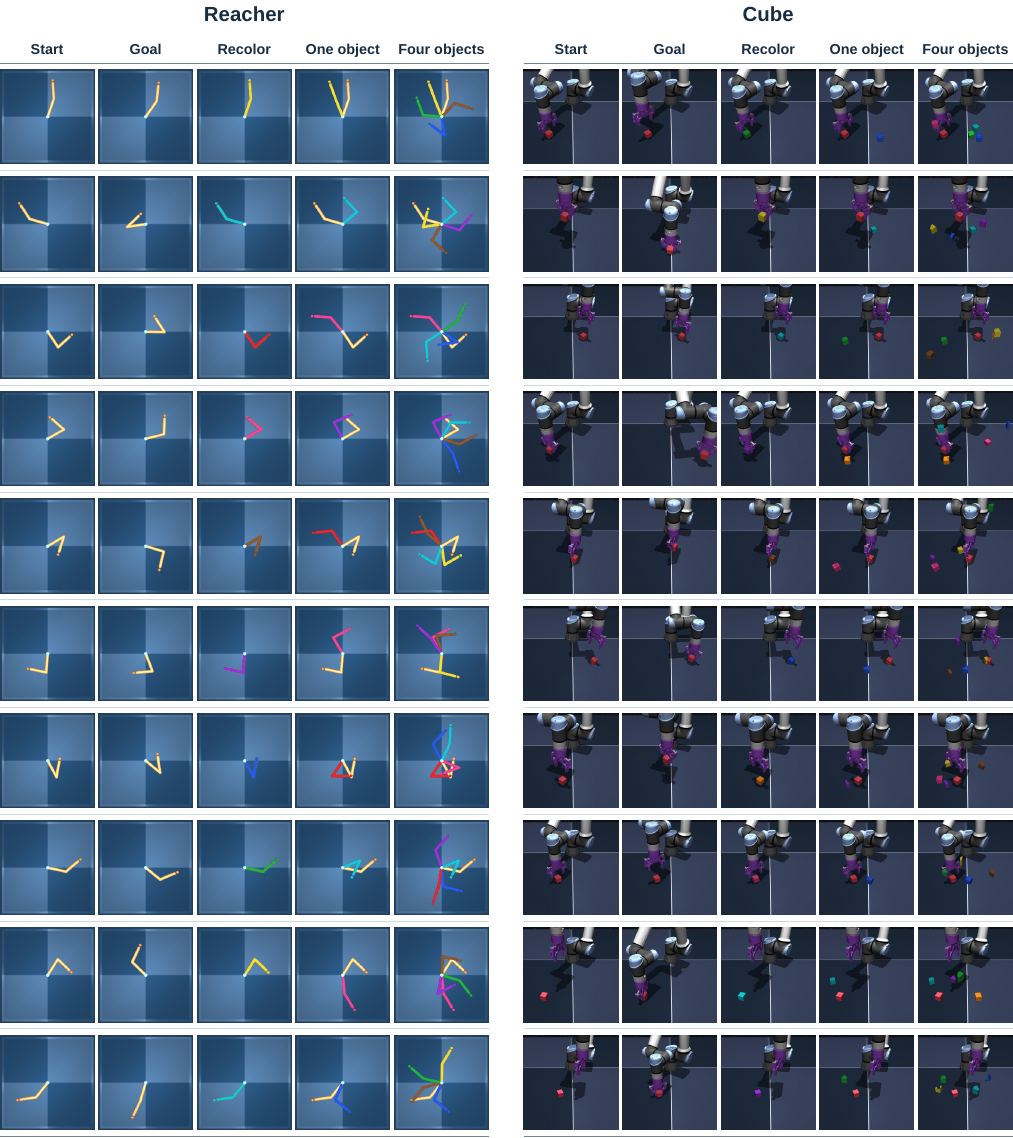}
    \caption{\textbf{Visual perturbations in Reacher and Cube.} We apply each perturbation to the goal and all observations used for planning. Additional arms and cubes can partially occlude the original objects while leaving the underlying dynamics unchanged. In Cube, the gripper retains its original appearance. Table~\ref{tab:cja-shifts} reports planning success across all test pairs.}
    \label{fig:cj-appearance-2}
\end{figure}

\clearpage
\subsection{Predicted Changes and Observed Motion}

\begin{figure}[!ht]
    \centering
    \includegraphics[width=\linewidth,height=0.78\textheight,keepaspectratio]{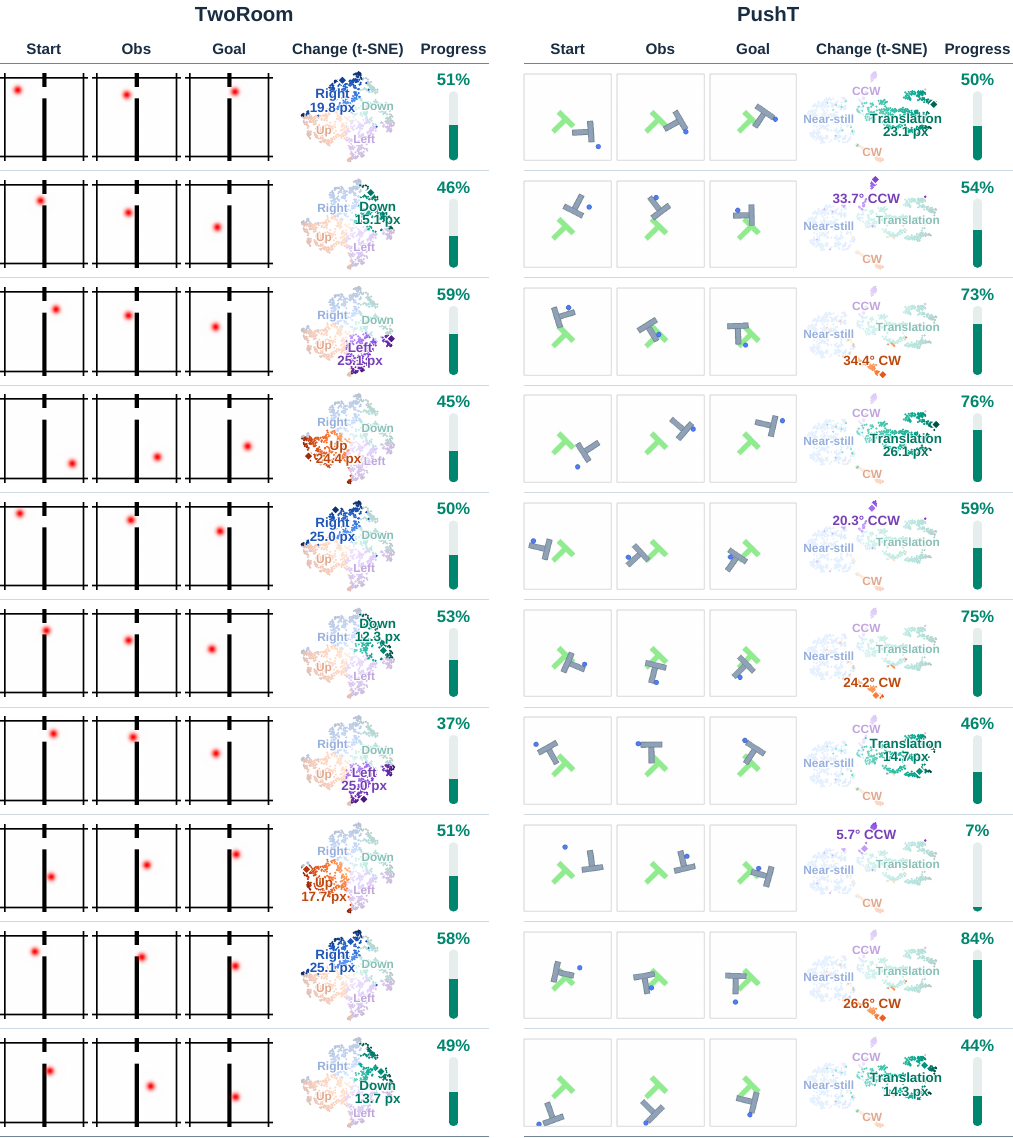}
    \caption{\textbf{Five-step predictions in TwoRoom and PushT.} Start, Obs, and Goal show recorded frames at steps 0, 15, and 25. Given the observation at step 10 and the subsequent five actions, ChangeJEPA predicts the motion up to step 15. The diamond marks this prediction in a shared t-SNE projection for each task. Colors indicate observed motion, and darker shades within each group indicate larger predicted changes. CW and CCW denote clockwise and counterclockwise rotation.}
    \label{fig:cj-motion-1}
\end{figure}

\clearpage
\begin{figure}[!ht]
    \centering
    \includegraphics[width=\linewidth,height=0.84\textheight,keepaspectratio]{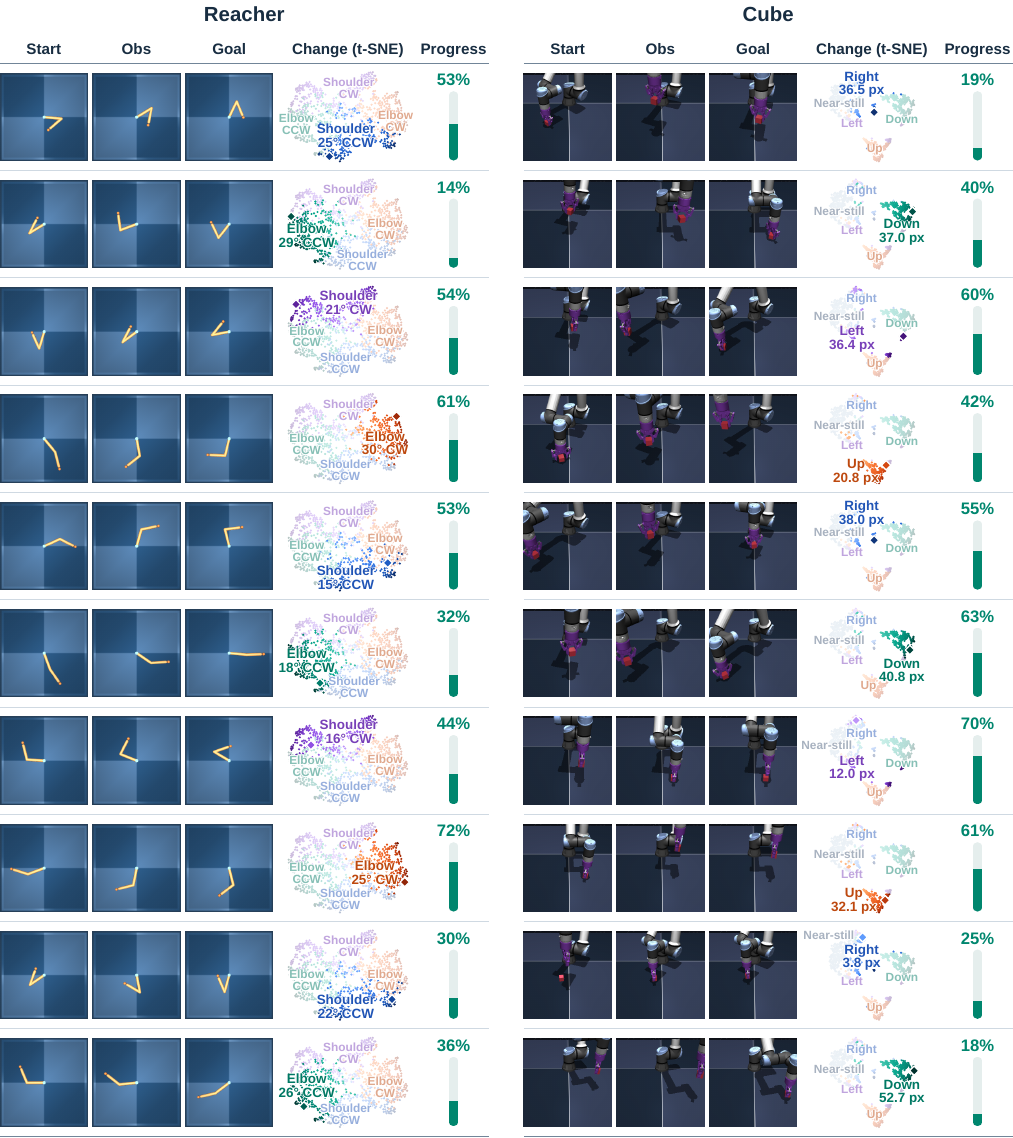}
    \caption{\textbf{Five-step predictions in Reacher and Cube.} The Reacher projection uses both joint rotations, and the label identifies the joint with the larger observed rotation. The Cube projection uses the cube's image displacement and change in log scale. Labels indicate its dominant image-plane direction. In Figures~\ref{fig:cj-motion-1} and~\ref{fig:cj-motion-2}, progress is $\max(0,1-d_{15}/d_0)$ expressed as a percentage, where $d_t$ measures the observed distance to the recorded goal, excluding the PushT pusher and Cube gripper.}
    \label{fig:cj-motion-2}
\end{figure}

\clearpage
\subsection{Spatial Sensitivity of Five-Step Predictions}

\begin{figure}[!ht]
    \centering
    \includegraphics[width=\linewidth,height=0.80\textheight,keepaspectratio]{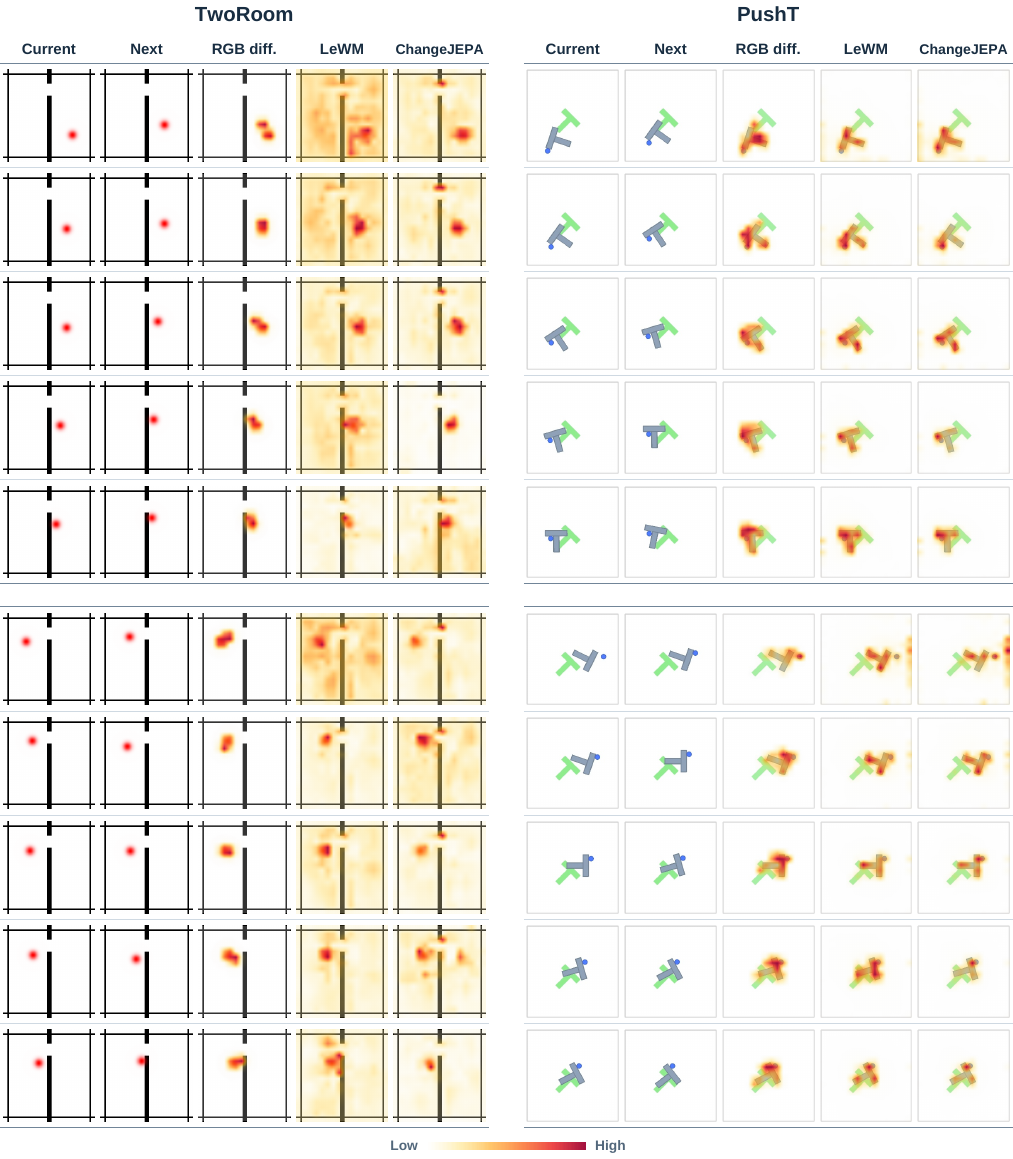}
    \caption{\textbf{Patch occlusion in TwoRoom and PushT.} Each group of five rows follows one trajectory over consecutive five-action intervals. RGB diff.\ shows the mean absolute change in pixel values within each patch. The last two columns show how masking individual patches affects LeWM's predicted embedding and ChangeJEPA's predicted change on the goal coordinates. Warmer colors indicate stronger responses within each map.}
    \label{fig:cj-spatial-1}
\end{figure}

\clearpage
\begin{figure}[!ht]
    \centering
    \includegraphics[width=\linewidth,height=0.84\textheight,keepaspectratio]{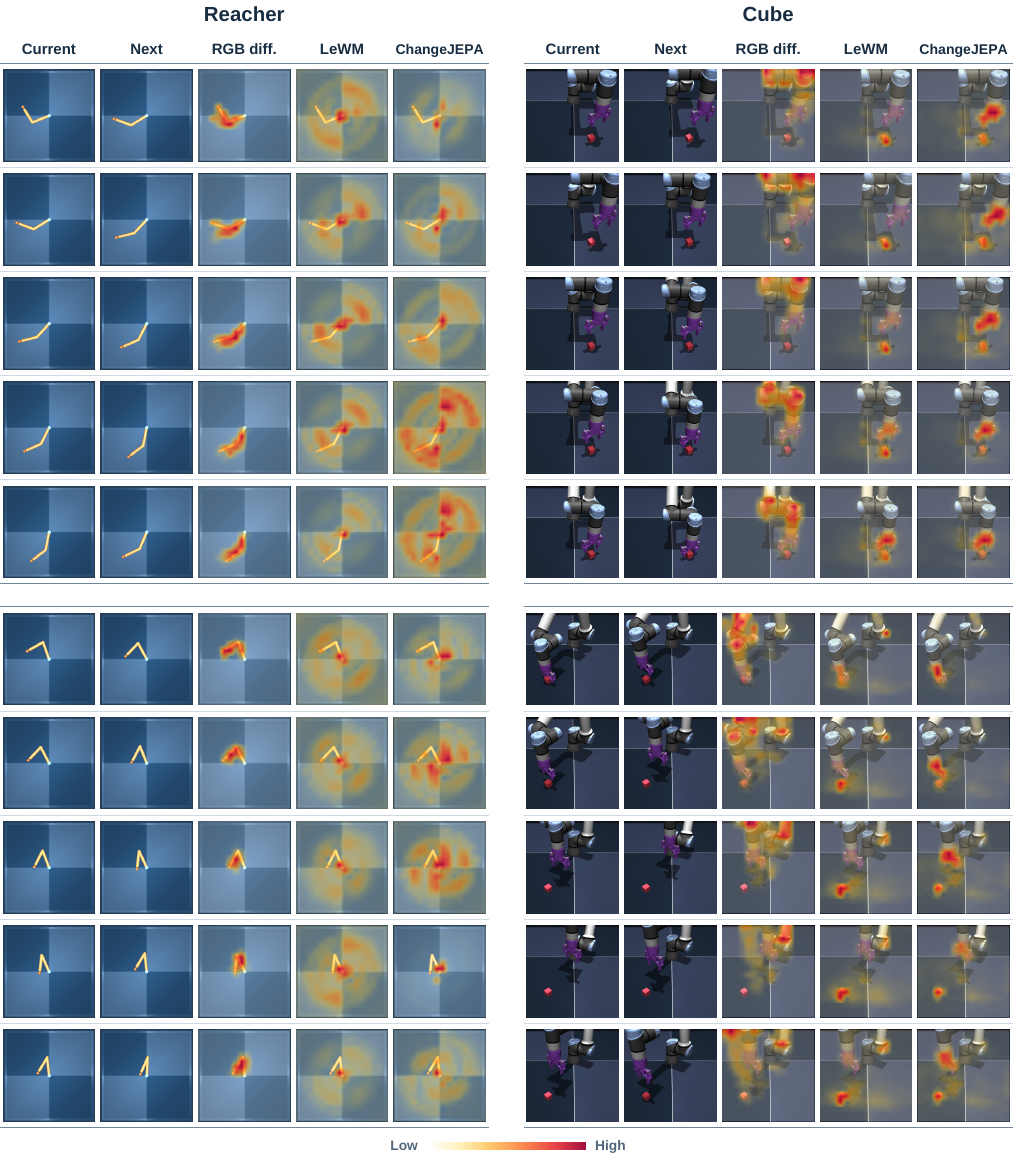}
    \caption{\textbf{Patch occlusion in Reacher and Cube.} In Reacher, a nearly stationary joint can strongly influence the predicted motion. In Cube, arm motion and shadows can dominate the RGB difference even when the cube barely moves. For visualization, we normalize each response map to unit sum, average across fits, and scale each panel to its own peak. Table~\ref{tab:cja-patch} reports spatial alignment before display normalization.}
    \label{fig:cj-spatial-2}
\end{figure}

\clearpage
\subsection{Planning Failures}

\begin{figure}[!ht]
    \centering
    \includegraphics[width=\linewidth,height=0.65\textheight,keepaspectratio]{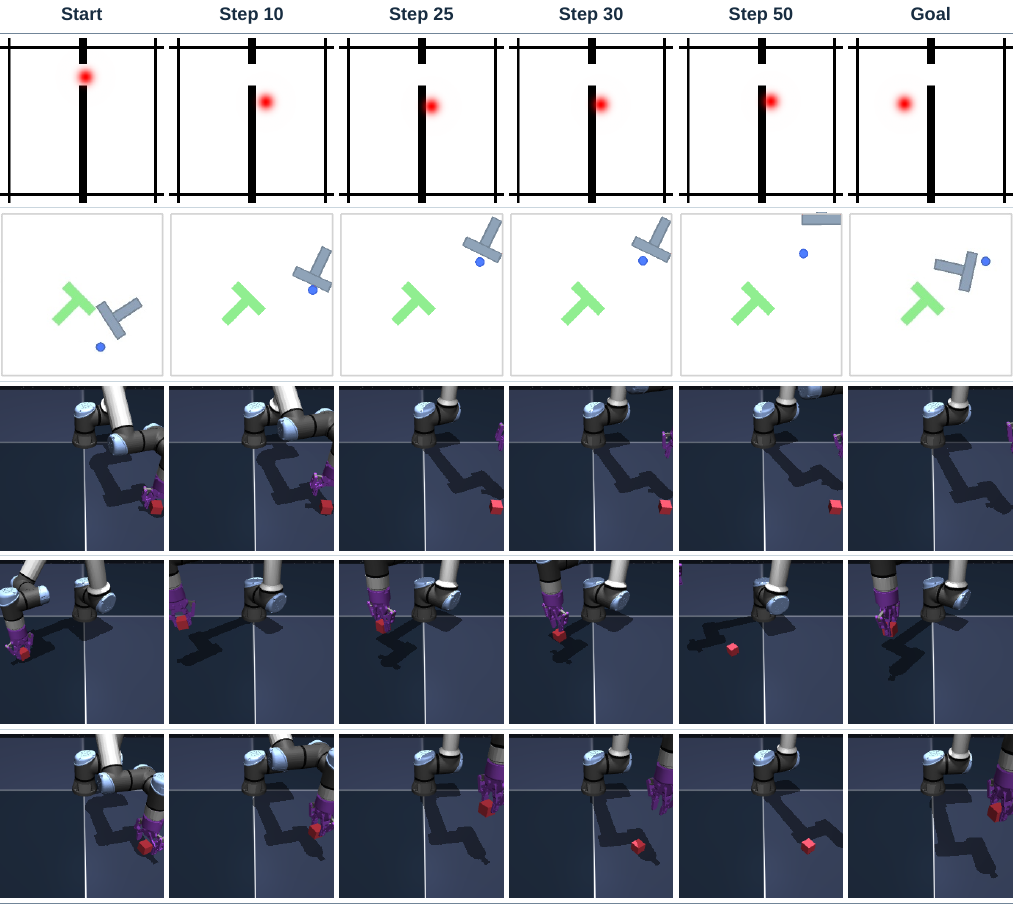}
    \caption{\textbf{Failed closed-loop executions.} The first row shows the only TwoRoom pair with a failure. The remaining rows show all four pairs that fail across all six fits. The block overshoots in PushT. In Cube, the goal coordinates are missing in the first case, and the gripper separates from the cube during correction in the last two. Steps 25, 30, and 50 mark the end of the initial plan, the first correction, and the execution budget, respectively.}
    \label{fig:cj-failures}
\end{figure}

\section{Limitations}
\label{app:limitations}

In all four simulated tasks, we specify which changes matter and measure them using known object colors and geometry. This makes goal estimation sensitive to recoloring (Appendix~\ref{app:cja-visual}). In Cube, depth and occlusion can both reduce visible area, so accurate predictions of apparent scale can still misrank physical outcomes. Learning which changes matter from interaction and combining multiple views could improve transfer to unfamiliar environments.

\end{document}